\documentclass{article} 
\usepackage{iclr2027_conference,times}

\usepackage{amsmath,amsfonts,bm}

\def\eqref#1{equation~\ref{#1}}

\def\1{\bm{1}}

\DeclareMathAlphabet{\mathsfit}{\encodingdefault}{\sfdefault}{m}{sl}
\SetMathAlphabet{\mathsfit}{bold}{\encodingdefault}{\sfdefault}{bx}{n}

\usepackage{hyperref}
\usepackage{url}
\usepackage{booktabs}
\usepackage{multirow}
\usepackage{graphicx}
\usepackage{caption}
\usepackage{wrapfig}
\usepackage[table]{xcolor}
\definecolor{gainblue}{RGB}{0,90,160}
\definecolor{phgray}{RGB}{140,140,140}
\newcommand{\gain}[1]{{\scriptsize\color{gainblue}$\uparrow$#1}}
\newcommand{\bs}[1]{\textbf{#1}}
\graphicspath{{../}{./}}

\title{CrossWAM: Imagine, Execute, Refine for Zero-Shot Cross-Embodiment Manipulation}

\iclrfinalcopy

\author{%
  Qiwei Li$^{1,2,3}$
  \quad
  Jun Guo$^{2,3,4}$
  \quad
  Xicheng Gong$^{1}$
  \quad
  Nan Sun$^{2,3,4}$
  \quad
  Peiyan Li$^{5}$
  \\
  \textbf{Xinghang Li}$^{2,3}$
  \quad
  \textbf{Tao Kong}$^{2,3}$
  \quad
  \textbf{Yadong Mu}$^{1*}$
  \quad
  \textbf{Jiahuan Zhou}$^{1}$\thanks{Corresponding Author}
  \\
  \\
  $^1$Wangxuan Institute of Computer Technology, Peking University 
  \quad 
  $^2$Xiaomi Robotics
  \\
  $^3$Beijing Key Laboratory of Intelligent Driving Foundation Models and Simulations
  \\
  $^4$Tsinghua University
  \quad
  $^5$CASIA
  \\
  \\
  \url{https://qiweili00.github.io/CrossWAM-Page/}
}

\begin{document}

\maketitle

\begin{abstract}

Generalist robot policies, including vision-language-action (VLA) models and world-action models (WAMs), are typically pre-trained on data from many embodiments and then fine-tuned for one fixed robot, camera, and control interface. This coupling makes a trained policy difficult to reuse once the robot morphology or the camera configuration changes, even when the task and the underlying object dynamics are unchanged. We therefore study zero-shot cross-embodiment transfer, in which a policy trained on a single source embodiment must control robots never seen during training, under camera configurations never seen either, without collecting any target demonstration. Our starting point is that, how a task should unfold (how objects move and how contacts form) is largely independent of the robot that executes it, whereas the source robot's appearance is tightly bound to one particular arm and camera. Building on this observation, CrossWAM comprises three components. First, we make the imagined future of a world-action model embodiment-agnostic, removing the source arm by video inpainting and re-expressing its motion as an abstract gripper trace. Second, because a viewpoint change reprojects the same world state onto different pixels and thereby biases the predicted actions, we close the loop with an \textit{imagination--observation refiner} that compares the imagined future against what actually happened after execution and corrects the actions not yet executed. Third, an asynchronous denoising schedule assigns fewer denoising steps to near-future frames, reducing first-video latency by $48.5\%$. On the bimanual RoboTwin~2.0 benchmark, which jointly varies embodiment and camera pose, CrossWAM improves success rate by up to $22.1\%$ over the strongest prior method, and real-robot experiments on two platforms confirm that it transfers under simultaneous embodiment and viewpoint shift.

\end{abstract}

\section{Introduction}


Robot foundation models, such as vision-language-action (VLA) models and world-action models (WAMs), have substantially advanced generalist robot control by translating open-vocabulary language goals into executable motions and, increasingly, predicting how those actions will change the world~\citep{ma2026survey,wang2026world}. These models are commonly pretrained on data collected from multiple robots and then fine-tuned on the target platform, so the deployment robot is usually already represented during training. In practice, however, the hardware and deployment environment keep changing, a general-purpose policy should therefore transfer to a robot and camera configuration that were never seen during training. Recent work has begun to address this cross-embodiment setting~\cite{chen2024mirage,yan2026zeta}, but it typically assumes that the camera configuration stays fixed. This assumption is restrictive for a general-purpose policy: real deployments often change the camera height, viewpoint, or intrinsics, and a relocated camera alters the image even when the scene and the task are unchanged. In this work, we study zero-shot cross-embodiment manipulation under simultaneous changes in both the robot embodiment and the camera configuration, without any target-robot demonstration or fine-tuning.

\begin{figure}[t]
\centering
\includegraphics[width=0.95\linewidth]{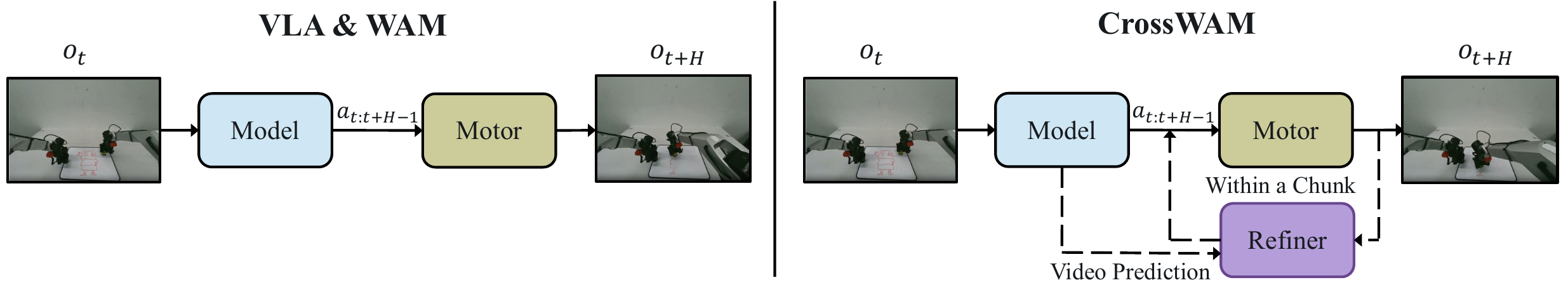}
\caption{A conventional policy predicts a within-chunk action and executes it open loop, so errors caused by embodiment and camera shifts cannot be corrected until the chunk ends. CrossWAM retains the predicted future video and feeds the post-action observation to a refiner, which updates the remaining actions within the chunk and closes the control loop.}
\label{fig:motivation}
\end{figure}

This setting presents two fundamental challenges. First, robots with different link geometries and appearances are rendered differently in the image, even when they interact with the same scene and perform the same task. Second, robot datasets are usually collected with a fixed robot and a few fixed cameras, so the mapping from image observations to spatial locations stays nearly constant throughout training; a higher or lower camera at deployment silently invalidates this mapping, biasing the predicted actions without producing any explicit failure signal within an action chunk.

To tackle these challenges, world-action models are a natural starting point, because their imagined futures explicitly encode task progress and object interactions—semantics that are largely independent of the particular robot executing the motion~\citep{ye2026world}. Our key observation is that such a predicted future can serve as a more transferable interface than raw robot actions. Recent work such as Fast-WAM~\citep{yuan2026fast} shows that video supervision is useful mainly during training and that the costly future generation can be dropped at inference to reduce latency. Our observation offers a complementary perspective: in the cross-embodiment setting, retaining the imagined future at inference provides an additional, transferable interface that helps bridge unseen embodiments and viewpoints. The difficulty is that an unconstrained future video also reproduces the source robot's links, textures, and camera-specific projection, precisely the appearance cues that impede transfer to unseen embodiments and viewpoints.

Building on these observations, we introduce CrossWAM, a world-action model for zero-shot cross-embodiment manipulation, with three components. First, we train the model to predict an embodiment-agnostic future by explicitly removing the source robot from the video. To preserve motion information, we render a trace connecting the robot's end-effector positions over time. Second, unlike approaches that use future prediction only as an auxiliary training objective, CrossWAM retains this representation at inference time and uses it to guide action generation. Specifically, because task progress and object interactions modeled by a world-action model are largely independent of the robot embodiment and camera configuration, we introduce an imagination--observation refiner. The refiner compares the predicted future with the real observation and corrects the  actions not yet executed. As illustrated in Figure~\ref{fig:motivation}, rather than being emitted once as a feed-forward signal for an open-loop chunk, the imagination becomes a reference that the robot is continually corrected against, which is what provides robustness to embodiment and viewpoint shifts. Third, to reduce inference latency, we propose an asynchronous denoising mechanism that allocates more denoising steps to distant and uncertain frames while emitting near-future frames early.

In summary, our contributions are threefold:
\begin{enumerate}

    \item We formulate a strict zero-shot cross-embodiment manipulation setting in which both the robot embodiment and the camera configuration can differ from those during training.
    \item We propose CrossWAM, which combines embodiment-agnostic future imagination, an imagination--observation refiner, and an asynchronous denoising mechanism for closed-loop adaptation under embodiment and viewpoint shifts.
    \item On the RoboTwin~2.0 benchmark and on real ARX and Piper platforms, CrossWAM improves success under embodiment shift, viewpoint shift, and their combination, outperforming prior VLA and WAMs by a clear margin.
\end{enumerate}

\section{Related Work}

\textbf{Robot foundation models.} Robot foundation models aim to transfer the broad capabilities of large-scale visual and language models to physical interaction. Vision-language-action (VLA) models combine visual and language understanding with low-level control by adapting pretrained vision-language models to robot trajectories. Early systems demonstrated that large-scale vision-language pretraining can transfer semantic knowledge to manipulation~\citep{brohan2022rt,brohan2023rt}, while later generalist policies extended training across heterogeneous robot platforms~\citep{team2024octo,kim2024openvla,black2024pi_0,intelligence2025pi_05,bjorck2025gr00t}.

Another line of work augments action prediction with explicit modeling of the future~\citep{kim2026cosmos,ye2026world,zhang2026native,wang2026world}. World-action models predict future observations conditioned on the current scene, language instruction, thereby exposing task progress and object interactions as an intermediate predictive signal. Recent studies have explored alternative supervision targets~\citep{guo2026unified,bi2026motus,yan2026flex,yang20264d,chen2026flowwam} and model designs~\citep{cai2026aha,zhao2026faster,li2026efficient} to improve both training efficiency and inference speed. In particular, Fast-WAM~\citep{yuan2026fast} shows that future imagination can be omitted during inference to reduce computational latency. Our work shares the premise that future prediction is useful for robot control, but differs in how the future is represented and used. CLOVER~\citep{bu2024closed} generates visual sub-goals with a video model and refines actions from the error between the observation and the sub-goal. Its sub-goals contain the training robot, however, and it does not address embodiment or camera shift.

Despite their strong capabilities, most existing robot foundation models follow a paradigm of pretraining on large-scale, diverse robot datasets followed by fine-tuning on a specific target platform. Their performance can degrade substantially when deployed with robot embodiments or camera configurations that were not observed during training~\citep{yan2026zeta,heo2026anycamvla}.

\textbf{Cross-embodiment transfer.} Existing cross-embodiment research can be broadly divided into two directions. The first studies how cross-embodiment data can improve the learning of a general robot policy. A common strategy is to construct a shared action space that reduces the dependence on robot-specific action coordinates. These spaces may be hand-crafted action space~\citep{liu2025rdt,liu2026g0}, or learned from demonstrations ~\citep{ye2025latent,zheng2025universal,bu2025univla,li2026rotvla,kang2026x}. Other methods preserve a shared backbone while introducing embodiment-specific interfaces~\citep{wang2024scaling,zheng2026x,wu2026cei}. 

The second direction focuses on cross-embodiment deployment under few-shot~\citep{ren2025motion,zhi2026motif}, one-shot~\citep{he2026jepa,kedia2025one}, or zero-shot protocols~\citep{chen2024mirage,liu2026rdt2,zha2026lap,yan2026zeta,wang2026xrzero,piseno2026cloak}. ~\citep{chen2024mirage,chen2024rovi} proposed visual transformation methods that inpaint and repaint the source robot to make observations from different robots more compatible to training datasets. Know Thyself~\citep{hu2021know} masks robot pixels using the URDF and camera calibration, trains a video model that predicts only the world, and plans through an analytical robot model. Shadow~\citep{lepert2025shadow} replaces the robot in training and test images with a composite mask of the source and target robots, which requires the target robot to be known at training time. RDT2~\citep{liu2026rdt2} and XRZero-G0~\citep{wang2026xrzero} collect large-scale embodiment-agnostic UMI~\citep{chi2024universal} data. ZETA~\citep{yan2026zeta} has done empirical analysis and shown that a uniform state-action representations and embodiment diversity in pretraining datasets improves cross-embodiment transfer. However, most of these methods assume that the relative placement of the robot and camera remains unchanged, which is difficult to satisfy in practice.

\textbf{Camera-viewpoint robustness.}
Existing methods address viewpoint shifts through three broad strategies. The first learns geometry-aware or viewpoint-invariant representations. Depth, point clouds, and learned three-dimensional features can provide a more stable description of the scene than raw RGB observations~\citep{ze20243d,abouzeid2025geoaware}. The second strategy augments training trajectories with camera perturbations or synthesized views~\citep{tian2024view,chen2024rovi,pang2025learning}. The third strategy performs view conversion at inference time. AnyCamVLA~\citep{heo2026anycamvla} applies transform test-time images toward the viewpoint expected by the VLA, enabling zero-shot adaptation. However, these methods may require additional sensors, increased latency, while exhaustive coverage of all possible viewpoints remains impractical.

\begin{figure}[t]
\centering
\includegraphics[width=1\linewidth]{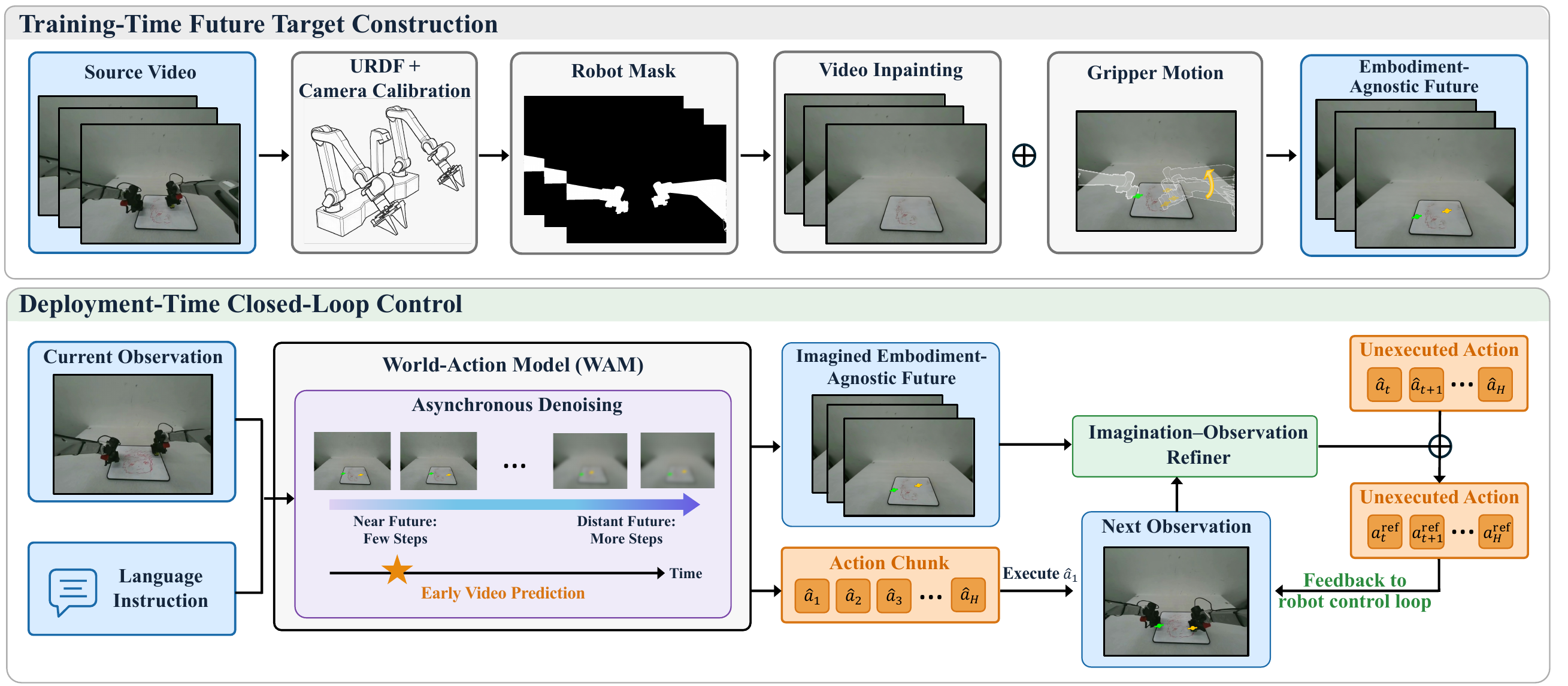}
\caption{\textbf{CrossWAM pipeline.} During training, source demonstration videos are converted into embodiment-agnostic future targets. At deployment, the WAM predicts the imagined future and an action chunk; asynchronous denoising emits near-future frames early, and the imagination--observation refiner compares the imagined future with observation to correct the unexecuted action.}
\label{fig:Pipeline}
\end{figure}

\section{Method}
\label{sec:method}

\subsection{Problem Formulation and Preliminary}
\label{sec:problem}
Let $\mathcal{E}_{\rm train}=\{e_1,e_2,\ldots\}$ denote the set of source embodiments and $\mathcal{C}_{\rm train}=\{c_1,c_2,\ldots\}$ the set of camera configurations seen during training, each comprising the camera intrinsic and extrinsic parameters. Let $e'$ and $c'$ denote the embodiment and the camera configuration at deployment. The policy is trained on a dataset $\mathcal{D}^{(\mathcal{E}_{\rm train},\mathcal{C}_{\rm train})}$ consisting of images, language instructions, and actions. The training objective is
\begin{equation}
  \theta^* = \arg\min_\theta \mathcal{L}(\theta;\mathcal{D}^{(\mathcal{E}_{\rm train},\mathcal{C}_{\rm train})}). 
  \label{eq:problem line1}
\end{equation}
At deployment, the policy generates an action chunk of chunk $H$ for the target embodiment and camera configuration:
\begin{equation}
  a_{t:t+H-1} \sim \pi_{\theta^*}(o_t^{(e',c')},\ell),
  \label{eq:problem line2}
\end{equation}
where $o_t^{(e',c')}$ is the observation and $\ell$ is the language instruction.  Crucially, we do \emph{not} require $(e',c')$ to appear in the training data.

\paragraph{World-action model.} CrossWAM builds on the world-action model that couples future prediction with action generation. Given the current observation $o_t$ and instruction $\ell$, the world-action model jointly predicts a future observation sequence and the corresponding action chunk, and is trained with a flow-matching objective on both branches. 


\subsection{Embodiment-agnostic future targets}

An unconstrained future prediction reproduces the source robot's links, texture, and camera-specific projection, giving the model a shortcut that ties the imagined future to one particular arm and thus hurts cross-embodiment transfer. To make the WAM learn embodiment-agnostic dynamics, we replace the raw future with a target in which the robot is removed but its task-relevant motion is preserved. As shown in Figure~\ref{fig:Pipeline}, given a source video $I_{1:T}$, we first render the source URDF under the camera calibration to obtain a binary robot mask $M_{1:T}$, and then apply a video inpainting operator, DiffuEraser~\citep{li2025diffueraser}, to fill the masked region from neighboring frames:
\begin{equation}
  B_t = \operatorname{Inpaint}(I_{1:T},M_{1:T})_t.
  \label{eq:inpaint}
\end{equation}
Removing the robot entirely would also remove the interaction cue needed to predict control. We therefore project the end-effector pose into a small set of keypoints $q_t$ and draw a canonical gripper trace $\mathcal{T}(q_t)$. The embodiment-agnostic future target is constructed as:
\begin{equation}
  I'_t = {\rm Composite}\big(B_t,\mathcal{T}(q_t)\big),
  \label{eq:render}
\end{equation}
where ${\rm Composite}(\cdot,\cdot)$ overlays the trace onto the inpainted frame. The trace records where the gripper is, where it is moving, and how it approaches an object, while discarding the source link visual identity. For bimanual robots, left and right traces use separate colors. Given the observation and instruction, CrossWAM jointly predicts a future video $\widehat{I}'_{t+1:t+H/n}$, and an action chunk $\widehat a_{t:t+H-1}$, where $n$ is the temporal down-sampling factor of the video relative to the actions. As is common in world-action models, we set $n=4$ and $H=32$. 



\subsection{Imagination--observation action refinement}
Conventional VLA and WAM policies predict an action chunk and execute it open-loop, receiving no feedback until the entire chunk has been consumed.  Executing a chunk this way lets errors from action prediction and execution accumulate, and deploying on an unseen embodiment aggravates the problem: a different arm geometry and a relocated camera both make the same world state project to different pixels, so an action that is optimal for the source setup is systematically biased for the target. CrossWAM instead closes an imagination–observation feedback loop around the chunk.

Throughout, each action is written in the world-frame end-effector space detailed in Section~\ref{sec:overall}, $\hat{a}_\tau=\big(\hat{a}^{\rm L}_\tau,\hat{a}^{\rm R}_\tau\big)$ with $\hat{a}^{m}_\tau=(\hat{p}^{m}_\tau,\hat{q}^{m}_\tau,\hat{g}^{m}_\tau)$ for $m\in\{{\rm L},{\rm R}\}$, where $\hat{p}^{m}_\tau\in\mathbb{R}^3$ is a translation, $\hat{q}^{m}_\tau\in\mathbb{R}^4$ a rotation represented as a unit quaternion, and $\hat{g}^{m}_\tau\in\mathbb{R}$ a scalar gripper command. Concretely, after the first $n \cdot j$ actions of the chunk have been executed, the target robot observes $o_{t+n \cdot j}$, and a refiner $\mathcal{R}_\psi$ compares this observation against the imagined future $\widehat{I}'_{t+j}$ predicted for the same time index,
\begin{equation}
  \big(\delta^{\rm L},\,\delta^{\rm R}\big) = \mathcal{R}_\psi\big(\widehat{I}'_{t+j},\, o_{t+n \cdot j}\big), \qquad \delta^{m}\in\mathbb{R}^3, \qquad j=1,2,\ldots
  \label{eq:refiner eq}
\end{equation}
which emits one translation offset per arm. We correct the translation only, because an embodiment or viewpoint change corrupts the pixel-to-position mapping and therefore displaces where an action lands much more than how the gripper is oriented on arrival. The offset is subtracted from every action that has not yet been executed, leaving the rotation and gripper channels untouched,
\begin{equation}
  a^{{\rm ref},m}_{\tau}=\big(\hat{p}^{m}_{\tau} \mathbin{-} \delta^{m},\; \hat{q}^{m}_{\tau},\; \hat{g}^{m}_{\tau}\big),
  \qquad m\in\{{\rm L},{\rm R}\},\qquad \tau=t+n\cdot j,\ldots,t+H-1.
  \label{eq:refine}
\end{equation}
The refiner is called once per imagined frame, i.e., every $n$ actions. Successive offsets therefore accumulate: each call updates the remaining translations as $\hat{p}^{m}_{\tau}\leftarrow\hat{p}^{m}_{\tau}-\delta^{m}$. The refiner thus turns the discrepancy between what should happen and what actually happened into an error signal that corrects the remaining actions. This converts chunk-level execution from an open-loop rollout into closed-loop trajectory tracking, with the imagined future as the reference, the post-action observation as the measurement, and the residual $\delta$ as the correction. 


\paragraph{Refiner training.} We construct refiner training examples directly from the source-embodiment action trajectories. For each trajectory time $t$, we form $2H+1$ ordered pairs, $(t,t)$, $(t,t+h)$, and $(t+h,t)$ for $h\in\{1,\ldots,H\}$, where the first index gives the state from which the imagined future is generated and the second gives the observation used as the feedback target. The refiner is trained to predict the relative action that moves from the first state to the second. The matched pair $(t,t)$ represents an aligned imagination--observation condition, whereas the offset pairs expose the refiner to progressively larger temporal discrepancies in both directions; this teaches it to correct sizeable end-effector deviations while staying stable when the imagined and observed states already agree. 

\paragraph{Embodiment-agnostic feedback.} During cross-embodiment deployment, the imagined future and the real observation can contain visually different robot bodies even when the underlying task state is similar. We address the two inputs to the refiner symmetrically. On the imagination side, the WAM predicts future motion using the embodiment-agnostic targets introduced above, where robot motion is represented by end-effector keypoints and canonical traces. On the observation side, we render the same canonical end-effector traces on images which aid the refiner model to realize the robot pose. The refiner can therefore compare the contact-point and end-effector discrepancies in a common visual representation, instead of learning to match the appearance of different robot bodies, which reduces the difficulty of residual prediction and makes the feedback signal less sensitive to embodiment-specific geometry and texture.

\begin{figure}[t]
\centering
\includegraphics[width=0.95\linewidth]{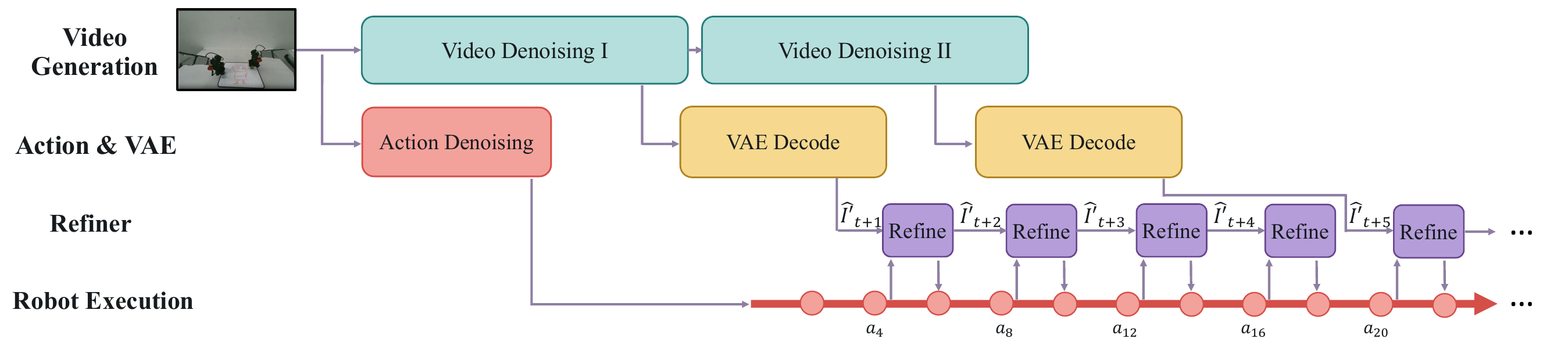}
\caption{\textbf{Asynchronous denoising and closed-loop deployment.} Near-future video latents receive fewer denoising steps than distant-future latents, allowing robot execution and action refinement to begin before all future frames have been generated.}
\label{fig:Asyn denoise}
\vspace{-5pt}
\end{figure}

\subsection{Asynchronous denoising}
\label{sec:async}
Explicit future generation dominates inference latency, because the video branch must be denoised before action refinement. To accelerate this step, we adopt diffusion forcing~\citep{chen2024diffusion} and, under its per-token noise-level formulation, denoise the near future ahead of the far future. The temporal down-sampling of the video VAE encodes the predicted future into two latents, whose noise levels at denoising step $s$ we denote by $k_{1}(s)$ and $k_{2}(s)$. We denoise the near latent ahead of the far latent, keeping $k_1\le k_2$ so the near latent is never noisier. During training we sample:
\begin{equation}
  k_2 \sim \mathcal{U}[0,1], \qquad k_1 \sim \mathcal{U}[0,\,k_2],
  \label{eq:async-train}
\end{equation}
and denoise the two latents jointly at $\tau_1=\phi(k_1),\tau_2=\phi(k_2)$, where $\phi$ is the flow-matching shift. During inference we run $T$ steps, driving the far level linearly to $0$  while advancing the near level $r$ times as fast,
\begin{equation}
  k_2(s) = 1 - \frac{s}{T}, \qquad k_1(s) = \max\!\Big(0,\; 1 - \frac{r\,s}{T}\Big), \qquad s=0,\dots,T.
  \label{eq:async-test}
\end{equation}

The near latent reaches $k_1=0$ at $s=T/r$ and is clamped there afterwards, so the near-future frames become available for the refiner, while the WAM keeps refining the distant future. We set $r=2$ in all experiments, which roughly halves the number of denoising steps for near future prediction.

\subsection{Overall}
\label{sec:overall}
For the action representation, we operate in a world-frame end-effector space rather than in robot-specific joint coordinates; each action consists of a three-dimensional end-effector translation, a four-dimensional rotation represented by quaternion, and one-dimensional gripper command. A robot-specific inverse-kinematics solver maps these commands to native controls, removing action-dimension and coordinate mismatches across embodiments.

Putting the components together, as shown in Figure~\ref{fig:Asyn denoise}, at each deployment step, CrossWAM follows an \textit{imagine––execute––refine} loop. Given the current observation, the action branch produces an initial action chunk in the shared world-frame interface, while the video branch concurrently denoises the future target sequence. The first action is dispatched as soon as it is available, without waiting for the full future video to finish. Every $n$ executed actions, the robot captures a new observation, and the refiner compares it with the asynchronously generated imagined future to predict residuals for the remaining chunk and these residuals are applied to the unexecuted actions.

\section{Experiment}



\subsection{Implementation Details}
\label{sec:impl}

\paragraph{Model architecture.}
Both the WAM and refiner are initialized from Wan2.2~\citep{wan2025wan}. The WAM predicts $8$ future images, which under a temporal down-sampling factor of $4$ correspond to an action chunk of $32$ steps. Following Fast-WAM~\citep{yuan2026fast}, the action and video streams form a mixture-of-experts (MoE) that shares a common backbone but keeps separate expert parameters for the two modalities. We also mask the attention between the action and video experts, so the action stream can be decoded without attending to the full video stream, which reduces inference latency. The refiner shares the same backbone architecture to predict residual actions.

\paragraph{Training details.}
Following prior work~\citep{guo2026unified}, we pre-train the model on 2400 hours of robot data collected on the Genie~G1 embodiment from AgiBotWorld-Beta~\citep{bu2025agibot} and InternData-A1~\citep{tian2026interndata}, with a batch size of $2048$ for $40\text{k}$ steps. We then post-train the model for the simulation and real world settings: on RoboTwin2.0~\citep{chen2025robotwin} with a batch size of $512$ for $3$ epochs, and on our real-robot data with a batch size of $512$ for 20$\text{k}$ steps. We construct the embodiment-agnostic future target for the head view and use the wrist-camera images in their raw form, without additional processing. 
All experiments are run on $32$ NVIDIA~H20 GPUs. 

\begin{table}[t]
\centering
\renewcommand{\arraystretch}{1.2}
\setlength{\tabcolsep}{3pt}\small
\caption{Randomized-scene test-time cross-embodiment results on the bimanual RoboTwin~2.0 benchmark (success rate, \%). The policy is trained on the source \textbf{Aloha-AgileX} embodiment under the default camera; \textbf{ARX} and \textbf{Franka} are unseen. Best per column in \textbf{bold}.}
\label{tab:benchmark-random}
\begin{tabular}{l ccc ccc ccc}
\toprule
\multirow{2}{*}{\textbf{Method}} & \multicolumn{3}{c}{\textbf{Aloha-AgileX} (source)} & \multicolumn{3}{c}{\textbf{ARX} (unseen)} & \multicolumn{3}{c}{\textbf{Franka} (unseen)} \\
\cmidrule(lr){2-4}\cmidrule(lr){5-7}\cmidrule(lr){8-10}
& Default & Raised & Lowered & Default & Raised & Lowered & Default & Raised & Lowered \\
\midrule
$\pi_{0.5}$ & 85.4 & 64.8 & 54.9 & 54.4 & 38.2 & 34.6 & 17.8 & 12.8 & 13.1 \\
LAP & 80.5 & 47.1 & 46.1 & 53.8 & 33.3 & 36.1 & 11.5 & 8.4 & 8.5 \\
RotVLA & 88.5 & 33.5 & 26.0 & 50.9 & 16.9 & 12.2 & 11.5 & 10.8 & 6.4 \\
StarVLA-$\alpha$ & 88.3 & 37.2 & 36.2 & 52.4 & 23.8 & 18.0 & 20.2 & 12.5 & 11.8 \\
Hy-VLA & 90.1 & 52.1 & 42.1 & 60.2 & 31.9 & 29.3 & 12.9 & 8.6 & 7.2 \\
\midrule
Fast-WAM & \bs{91.8} & 57.2 & 54.0 & 53.9 & 29.2 & 33.2 & 22.4 & 14.6 & 13.7 \\
LingBot-VA & 91.5 & 48.7 & 40.9 & 64.5 & 39.8 & 34.6 & 3.9 & 3.4 & 3.2 \\
X-WAM & 90.7 & 70.4 & 63.9 & 43.6 & 33.2 & 34.3 & 17.0 & 13.5 & 13.5 \\
\midrule
\rowcolor{gray!12}
\textbf{CrossWAM (ours)} & 91.5 & \bs{81.1} & \bs{72.0} & \bs{71.2} & \bs{60.7} & \bs{56.7} &\textbf{33.0} & \bs{26.4} & \bs{28.5} \\
\bottomrule
\end{tabular}%
\end{table}

\subsection{Simulation Results}
\label{sec:sim}

\paragraph{Benchmark and protocol.}

We evaluate on the bimanual \textbf{RoboTwin~2.0}~\citep{chen2025robotwin} benchmark. The model is trained on the source \textbf{Aloha-AgileX} embodiment under the default camera and tested on the seen Aloha-AgileX embodiment as well as two held-out target embodiments, \textbf{ARX} and \textbf{Franka}, with the camera set to the \textbf{default}, \textbf{raised}, or \textbf{lowered} configuration. The raised and lowered views are obtained by translating the camera vertically within $[-0.15,\,0.15]\,$m of the default height and adjusting its pitch so that the upper edge of the field of view stays aligned with the top of the workspace. Crossing the three views with the three embodiments yields nine embodiment--camera combinations, and for each combination we run $100$ episodes per task on all $50$ tasks, each episode with a different random seed, i.e., $5{,}000$ episodes per combination. We compare against both vision-language-action and world-action models: five VLA baselines, $\pi_{0.5}$~\citep{intelligence2025pi_05}, StarVLA-$\alpha$~\citep{ye2026starvla}, RotVLA~\citep{li2026rotvla}, Hy-VLA~\citep{zhang2026hy}, LAP~\citep{zha2026lap}, and three WAM baselines, Fast-WAM~\citep{yuan2026fast}, LingBot-VA~\citep{li2026causal}, and X-WAM~\citep{guo2026unified}. For the baselines, the Aloha-AgileX default-camera cells in Tables~\ref{tab:benchmark-random} and~\ref{tab:benchmark-clean} are the previously published numbers, which we report for consistency with prior work. All other cells, and all cells of $\pi_{0.5}$ and LAP, which have no official RoboTwin 2.0 results, are measured by us. StarVLA-$\alpha$ and Fast-WAM are released with joint-angle actions, which cannot be executed on ARX and Franka, so we retrain both with end-effector actions and use these checkpoints for all other cells of their rows. Their published default-camera numbers come from the official joint-space models; our end-effector reproductions reach $87.7$ / $87.9$ (StarVLA-$\alpha$) and $91.2$ / $91.6$ (Fast-WAM) in randomized / clean scenes, slightly below the published $88.3$ / $88.2$ and $91.8$ / $91.9$ because of the change of action space. 
Further evaluation details are provided in the Appendix~\ref{sec:sim-setting}.

Table~\ref{tab:benchmark-random} reports the randomized-scene results, and the clean-scene results in Table~\ref{tab:benchmark-clean} follow the same trend. The per-axis breakdown separates the two sources of shift. Under a pure viewpoint change on the \emph{seen} Aloha-AgileX embodiment, CrossWAM improves over the best baseline by $10.7\%$ and $8.1\%$  for the raised and lowered cameras, showing that the closed-loop refinement helps even when the robot is unchanged. Under a pure embodiment change with the default camera, it improves by $6.7\%$ on ARX, supporting our hypothesis that removing source-robot appearance from the imagined future aids cross-embodiment transfer. The margins are largest when the two shifts combine: on unseen ARX with a shifted camera, CrossWAM leads by $20.9\%$ and $22.1\%$, and averaged over all unseen-embodiment columns it exceeds every baseline by at least $17.6\%$.


\subsection{Real-World Results}
\label{sec:real-world}

\paragraph{Platform and tasks.}

\begin{figure}[t]
\centering
\includegraphics[width=\textwidth]{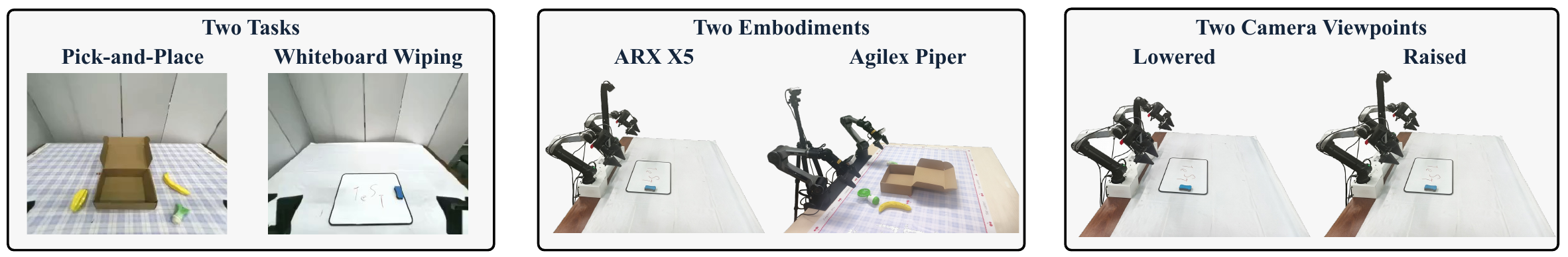}
\caption{Real-world evaluation setup. \textbf{Left:} the two tasks, Pick-and-Place and Whiteboard Wiping. \textbf{Middle:} the two embodiments, the source ARX~X5 and the unseen Piper. \textbf{Right:} the two camera viewpoints. Embodiment and viewpoint are varied independently and jointly.}
\label{fig:real-world}
\end{figure}

Figure~\ref{fig:real-world} summarizes the real-world setup along the three axes we vary: the task, the embodiment, and the camera viewpoint. All training data are collected on a bimanual ARX~X5 platform with RGB observations, language instructions, and end-effector actions. We consider two tasks that probe complementary capabilities. \emph{Pick-and-Place} requires the robot to grasp tabletop objects and place them into a box. \emph{Whiteboard Wiping} requires one arm to hold a whiteboard while the other arm grasps an eraser and wipes the board, which demands sustained contact and bimanual coordination. Beyond the source ARX X5, we deploy on an unseen Piper platform that differs in link geometry, appearance, and camera mounting. Each task is evaluated under four deployment conditions that progressively increase the gap from training. On the source ARX embodiment, we test the training camera (in-distribution) and a raised camera (a pure viewpoint shift). On the unseen Piper embodiment, we test two camera poses that differ from training, jointly shifting embodiment and viewpoint. For a fair comparison, we evaluate against Fast-WAM, fine-tuned from the same pre-trained weights as CrossWAM. We run $10$ trials per condition. 

\paragraph{Metrics.}

We report two complementary metrics per setting. \emph{Progress} measures how far the task advanced, in $25\%$ increments, whereas \emph{success} requires completing the task in full. For Pick-and-Place, half of the trials place four objects and the other half place three. Progress is the fraction of these objects delivered into the box. In a three-object trial, the first two contribute $25\%$ each and the third contributes $50\%$. For Whiteboard Wiping, progress is the percentage of the board wiped clean, also scored in $25\%$ increments, and success requires the board to be fully wiped.

\paragraph{Results.}
Table~\ref{tab:real-world} shows that the advantage of CrossWAM appears once the deployment condition departs from training. Averaged over the four conditions, success rises from $67.5\%$ to $85.0\%$ on Pick-and-Place and from $30.0\%$ to $45.0\%$ on Whiteboard Wiping. Training with the embodiment-agnostic future alone (CrossWAM w/o refiner) helps mainly where the embodiment changes, for instance from $20$ to $40$ on the lowered Piper view of Whiteboard Wiping. The refiner further improves the results from $60$ to $90$ on the raised view of ARX on Pick-and-Place, and it also raises both Piper views further, for example from $30$ to $40$ on the raised view of Whiteboard Wiping. This holds even though the refiner is trained only on source-embodiment data and never sees the Piper.


\begin{table}[t]
\centering
\renewcommand{\arraystretch}{1.15}
\setlength{\tabcolsep}{3.5pt}
\small
\caption{Real-world results. \emph{Progress} is the percentage of the task completed, scored in four levels ($0$, $25$, $50$, $75$, $100\%$); \emph{success} requires completing the whole task. Best per column in \textbf{bold}.}
\label{tab:real-world}
\begin{tabular}{l cccc c cccc c}
\toprule
& \multicolumn{5}{c}{\textbf{Pick-and-Place}} & \multicolumn{5}{c}{\textbf{Whiteboard Wiping}} \\
\cmidrule(lr){2-6}\cmidrule(lr){7-11}
& \multicolumn{2}{c}{ARX (seen)} & \multicolumn{2}{c}{Piper (unseen)} & & \multicolumn{2}{c}{ARX (seen)} & \multicolumn{2}{c}{Piper (unseen)} & \\
\cmidrule(lr){2-3}\cmidrule(lr){4-5}\cmidrule(lr){7-8}\cmidrule(lr){9-10}
\multirow{-3}{*}{\textbf{Method}} & Train & Rais. & Low. & Rais. & \multirow{-2}{*}{\textbf{Avg.}} & Train & Rais. & Low. & Rais. & \multirow{-2}{*}{\textbf{Avg.}} \\
\midrule
\multicolumn{11}{l}{\emph{Success rate}} \\
Fast-WAM (Pretrained) & \bs{90} & 70 & 50 & 60 & 67.5 & 50 & 30 & 20 & 20 & 30.0 \\
CrossWAM w/o refiner & \bs{90} & 60 & 60 & 70 & 70.0 & \bs{60} & 40 & \textbf{40} & 30 & 42.5 \\
\rowcolor{gray!12}
CrossWAM (ours) & \bs{90} & \bs{90} & \bs{80} & \bs{80} & \bs{85.0}\,\gain{17.5} & 50 & \bs{50} & \bs{40} & \bs{40} & \bs{45.0}\,\gain{15.0} \\
\midrule
\multicolumn{11}{l}{\emph{Progress}} \\
Fast-WAM (Pretrained) & \bs{97.5} & 77.5 & 72.5 & 77.5 & 81.2 & \bs{85.0} & 52.5 & 45.0 & 50.0 & 58.1 \\
CrossWAM w/o refiner & 95.0 & 82.5 & 80.0 & 82.5 & 85.0 & \bs{85.0} & 57.5 & 52.5 & 57.5 & 63.1 \\
\rowcolor{gray!12}
CrossWAM (ours) & \bs{97.5} & \bs{95.0} & \bs{87.5} & \bs{92.5} & \bs{93.1}\,\gain{11.9} & 82.5 & \bs{75.0} & \bs{62.5} & \bs{70.0} & \bs{72.5}\,\gain{14.4} \\
\bottomrule
\end{tabular}
\end{table}

\subsection{Analysis}
\label{sec:analysis}
\paragraph{Component ablation.}

\begin{figure}[t]
  \centering
  \begin{minipage}[t]{0.43\textwidth}
    \vspace{0pt}
    \centering
    \includegraphics[width=\textwidth]{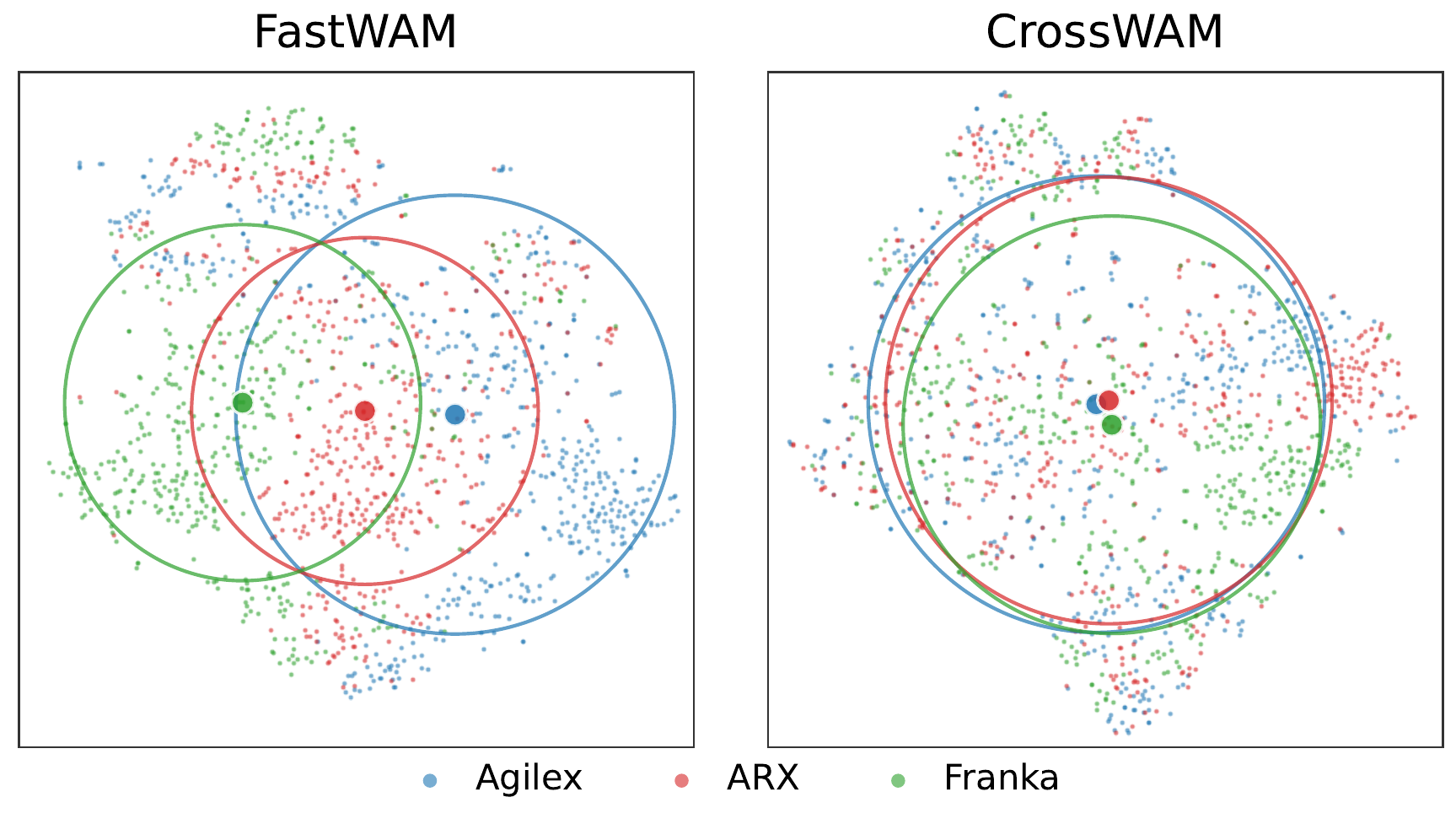}
    \captionof{figure}{t-SNE of middle-layer features for the same task across embodiments.}
    \label{fig:tsne}
  \end{minipage}
  \hfill
  \begin{minipage}[t]{0.55\textwidth}
    \vspace{0pt}
    \small
    \centering
    \renewcommand{\arraystretch}{1.2}
    \setlength{\tabcolsep}{4pt}
    \captionof{table}{Component ablation on ARX (RoboTwin~2.0 simulation, randomized scenes). D, R and L represent for Default, Raised and Lowered}
    \label{tab:ablation-components}
    \begin{tabular}{lcccc}
    \toprule
    Variant & D & R & L & Latency \\
    \midrule
    Fast-WAM & 53.9 & 29.2 &  33.2 & 559ms\\
    Fast-WAM (Pretrained) &  61.9 & 36.4 &42.0 & 559ms \\
    + Agnostic Future & 69.3 &  44.0&48.5& 559ms \\
    + Refiner & 58.7 & 31.5 & 39.9 &  559ms\\
    + Agnostic Future + Refiner & 71.0 & \textbf{60.9}& 56.4& 559ms \\
    \rowcolor{gray!12}
    \;\;+ Async (full) &  \textbf{71.2} & 60.7&\textbf{56.7} & \textbf{288ms} \\
    \bottomrule
    \end{tabular}
  \end{minipage}
\end{figure}

To verify that the gains originate from the proposed representation, we hold the backbone, training data, and action horizon fixed and add one component at a time to the Fast-WAM baseline (Table~\ref{tab:ablation-components}). Initializing Fast-WAM from our pre-trained backbone already improves robustness to camera changes. Training with embodiment-agnostic future accounts for the largest share of the improvement on unseen embodiments, supporting the view that source-robot appearance acts as a shortcut that the policy otherwise exploits. Without embodiment-agnostic future, refiner \emph{degrades} performance. The reason is what the refiner is asked to compare. Its correction is the discrepancy between the imagined future and the observation obtained after execution, which is informative only if the two are expressed in the same terms. Without the embodiment-agnostic target, the imagined future contains the source robot, while the observation contains a different arm. The dominant difference between the two inputs is the appearance of the robot body, not the task-relevant displacement of the end-effector. Once the embodiment-agnostic future is incorporated for training, this appearance mismatch is removed and the refiner instead delivers a marked improvement under shifted views. Finally, adding asynchronous denoising leaves success essentially unchanged while reducing latency. The latency we report is the time from receiving an observation to emitting the first predicted video, which is the quantity that gates how soon the refiner can act. It is measured on the deployment described in Appendix~\ref{sec:realworld-details}, where the model is split across two RTX~4090 GPUs, with the video generation and the refiner on one and the action expert and the VAE on the other.

\begin{figure}[t]
\centering
\includegraphics[width=0.62\linewidth]{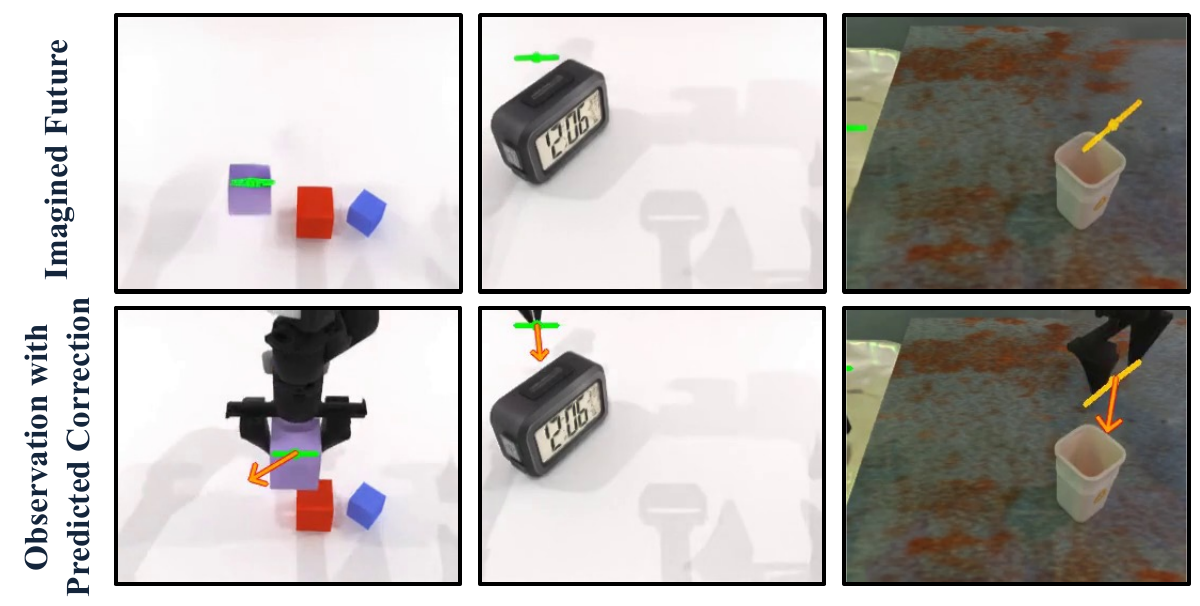}
\caption{Qualitative visualization of the imagination--observation refiner. \textbf{Top:} the imagined future. \textbf{Bottom:} the corresponding post-action observation overlaid with arrows denoting the prediction of the refiner.}
\label{fig:refiner-qualitative}
\end{figure}
\paragraph{Embodiment-agnostic representation.}
The ablation establishes that inpainted supervision improves transfer, but not why. We select trajectories of the same task performed by different embodiments from RoboTwin, encode each observation with the frozen model, and visualize the features of middle layer by t-SNE (Figure~\ref{fig:tsne}). Under raw-future supervision, features separate into compact clusters that coincide with embodiment identity. Under inpainted supervision, the same projection yields overlapping distributions in which embodiment is no longer the dominant factor of variation. We also calculate the quantitative metric that compute the inter-embodiment centroid distance and the intra-embodiment spread (mean distance of each embodiment's points to its own centroid). We report their ratio, cross / within, where a lower value indicates more embodiment-invariant. Training with embodiment-agnostic future achieve better score of 0.316 than with raw future 0.923.

\paragraph{What the refiner corrects.}

To make the correction mechanism concrete, Figure~\ref{fig:refiner-qualitative} visualizes the refiner's two inputs side by side: the imagined future and the post-action observation, on which we overlay arrows indicating the residual correction predicted by the refiner. When the embodiment or the camera differs from training, the same predicted action lands somewhere else in the world: in the figure, the executed motion leaves the block offset to one side, or the gripper reaches too far along the approach direction. Such offsets are small, but they decide whether a grasp, a placement, or a contact succeeds. The proposed refiner predicts a residual pointing back toward the imagined trajectory, and applying this residual to the unexecuted actions brings the rest of the chunk back onto the intended contact point.

\section{Conclusion}

We presented CrossWAM, a world-action model for zero-shot cross-embodiment manipulation under simultaneous embodiment and camera-pose shift. It integrates three components: an embodiment-agnostic future target that removes the source robot by video inpainting and re-expresses its motion as a canonical gripper trace, so the imagined future encodes task dynamics rather than robot appearance; an imagination--observation refiner that closes a feedback loop around the executed chunk, correcting the remaining actions from the discrepancy between the imagined future and the realized observation; and an asynchronous denoising schedule that emits near-future frames early to reduce inference latency. On the RoboTwin~2.0 benchmark and on real ARX and Piper platforms, CrossWAM improves success under embodiment shift, viewpoint shift, and their combination. More broadly, our results suggest a new way to exploit a world-action model's video-prediction capability at test time, rather than treating it merely as training-time supervision.
\clearpage 

\bibliography{iclr2027_conference}

@article{yuan2026fast,
  title={Fast-wam: Do world action models need test-time future imagination?},
  author={Yuan, Tianyuan and Dong, Zibin and Liu, Yicheng and Zhao, Hang},
  journal={arXiv preprint arXiv:2603.16666},
  year={2026}
}

@article{black2024pi_0,
  title={$\pi_0$: A Vision-Language-Action Flow Model for General Robot Control},
  author={Black, Kevin and Brown, Noah and Driess, Danny and Esmail, Adnan and Equi, Michael and Finn, Chelsea and Fusai, Niccolo and Groom, Lachy and Hausman, Karol and Ichter, Brian and others},
  journal={arXiv preprint arXiv:2410.24164},
  year={2024}
}

@article{intelligence2025pi_05,
  title={$\pi_{0.5}$: a Vision-Language-Action Model with Open-World Generalization},
  author={Intelligence, Physical and Black, Kevin and Brown, Noah and Darpinian, James and Dhabalia, Karan and Driess, Danny and Esmail, Adnan and Equi, Michael and Finn, Chelsea and Fusai, Niccolo and others},
  journal={arXiv preprint arXiv:2504.16054},
  year={2025}
}

@article{bjorck2025gr00t,
  title={Gr00t n1: An open foundation model for generalist humanoid robots},
  author={Bjorck, Johan and Casta{\~n}eda, Fernando and Cherniadev, Nikita and Da, Xingye and Ding, Runyu and Fan, Linxi and Fang, Yu and Fox, Dieter and Hu, Fengyuan and Huang, Spencer and others},
  journal={arXiv preprint arXiv:2503.14734},
  year={2025}
}

@article{kim2024openvla,
  title={Openvla: An open-source vision-language-action model},
  author={Kim, Moo Jin and Pertsch, Karl and Karamcheti, Siddharth and Xiao, Ted and Balakrishna, Ashwin and Nair, Suraj and Rafailov, Rafael and Foster, Ethan and Lam, Grace and Sanketi, Pannag and others},
  journal={arXiv preprint arXiv:2406.09246},
  year={2024}
}

@article{team2024octo,
  title={Octo: An open-source generalist robot policy},
  author={Team, Octo Model and Ghosh, Dibya and Walke, Homer and Pertsch, Karl and Black, Kevin and Mees, Oier and Dasari, Sudeep and Hejna, Joey and Kreiman, Tobias and Xu, Charles and others},
  journal={arXiv preprint arXiv:2405.12213},
  year={2024}
}

@article{brohan2022rt,
  title={Rt-1: Robotics transformer for real-world control at scale},
  author={Brohan, Anthony and Brown, Noah and Carbajal, Justice and Chebotar, Yevgen and Dabis, Joseph and Finn, Chelsea and Gopalakrishnan, Keerthana and Hausman, Karol and Herzog, Alex and Hsu, Jasmine and others},
  journal={arXiv preprint arXiv:2212.06817},
  year={2022}
}

@article{brohan2023rt,
  title={Rt-2: Vision-language-action models transfer web knowledge to robotic control},
  author={Brohan, Anthony and Brown, Noah and Carbajal, Justice and Chebotar, Yevgen and Chen, Xi and Choromanski, Krzysztof and Ding, Tianli and Driess, Danny and Dubey, Avinava and Finn, Chelsea and others},
  journal={arXiv preprint arXiv:2307.15818},
  year={2023}
}

@article{he2026jepa,
  title={JEPA: Joint-Embedding Predictive Architecture for One-shot Cross-Embodiment Imitation},
  author={He, Jingyang and Li, Guangrun and Zhang, Jieyu and Hou, Chengkai and Che, Zhengping and Zhang, Shanghang},
  journal={arXiv preprint arXiv:2605.20811},
  year={2026}
}

@inproceedings{kedia2025one,
  title={One-shot imitation under mismatched execution},
  author={Kedia, Kushal and Dan, Prithwish and Chao, Angela and Pace, Maximus A and Choudhury, Sanjiban},
  booktitle={2025 IEEE International Conference on Robotics and Automation (ICRA)},
  pages={15649--15656},
  year={2025},
  organization={IEEE}
}

@article{bu2025univla,
  title={Univla: Learning to act anywhere with task-centric latent actions},
  author={Bu, Qingwen and Yang, Yanting and Cai, Jisong and Gao, Shenyuan and Ren, Guanghui and Yao, Maoqing and Luo, Ping and Li, Hongyang},
  journal={arXiv preprint arXiv:2505.06111},
  year={2025}
}

@article{li2026rotvla,
  title={RotVLA: Rotational Latent Action for Vision-Language-Action Model},
  author={Li, Qiwei and Gong, Xicheng and Li, Xinghang and Li, Peiyan and Zhou, Quanyun and Ye, Hangjun and Zhou, Jiahuan and Mu, Yadong},
  journal={arXiv preprint arXiv:2605.13403},
  year={2026}
}

@inproceedings{ye2025latent,
  title={Latent action pretraining from videos},
  author={Ye, Seonghyeon and Jang, Joel and Jeon, Byeongguk and Joo, Se June and Yang, Jianwei and Peng, Baolin and Mandlekar, Ajay and Tan, Reuben and Chao, Yu-Wei and Lin, Bill Yuchen and others},
  booktitle={International Conference on Learning Representations},
  volume={2025},
  pages={28213--28239},
  year={2025}
}

@inproceedings{zheng2025universal,
  title={Universal actions for enhanced embodied foundation models},
  author={Zheng, Jinliang and Li, Jianxiong and Liu, Dongxiu and Zheng, Yinan and Wang, Zhihao and Ou, Zhonghong and Liu, Yu and Liu, Jingjing and Zhang, Ya-Qin and Zhan, Xianyuan},
  booktitle={2025 IEEE/CVF Conference on Computer Vision and Pattern Recognition (CVPR)},
  pages={22508--22519},
  year={2025},
  organization={IEEE}
}

@inproceedings{zheng2026x,
  title={X-vla: Soft-prompted transformer as scalable cross-embodiment vision-language-action model},
  author={Zheng, Jinliang and Li, Jianxiong and Wang, Zhihao and Liu, Dongxiu and Kang, Xirui and Feng, Yuchun and Zheng, Yinan and Zou, Jiayin and Chen, Yilun and Zeng, Jia and others},
  booktitle={International Conference on Learning Representations},
  volume={2026},
  pages={60580--60606},
  year={2026}
}

@article{wu2026cei,
  title={CEI: A Unified Interface for Cross-Embodiment Visuomotor Policy Learning in 3D Space},
  author={Wu, Tong and Li, Shoujie and Gong, Junhao and Guo, Changqing and Li, Xingting and Mu, Shilong and Ding, Wenbo},
  journal={IEEE Robotics and Automation Letters},
  year={2026},
  publisher={IEEE}
}

@article{wang2024scaling,
  title={Scaling proprioceptive-visual learning with heterogeneous pre-trained transformers},
  author={Wang, Lirui and Chen, Xinlei and Zhao, Jialiang and He, Kaiming},
  journal={Advances in neural information processing systems},
  volume={37},
  pages={124420--124450},
  year={2024}
}

@inproceedings{liu2025rdt,
  title={Rdt-1b: a diffusion foundation model for bimanual manipulation},
  author={Liu, Songming and Wu, Lingxuan and Li, Bangguo and Tan, Hengkai and Chen, Huayu and Wang, Zhengyi and Xu, Ke and Su, Hang and Zhu, Jun},
  booktitle={International Conference on Learning Representations},
  volume={2025},
  pages={29982--30009},
  year={2025}
}

@article{liu2026g0,
  title={G0. 5: One Autoregressive Stream for Robot Reasoning and Action},
  author={Liu, Yicheng and Dong, Zibin and Ye, Baijun and Yuan, Tianyuan and Jiang, Tao and Yang, Anqi and Cao, Shicheng and Liu, Haonan and Sun, Yue and Guo, Zihan and others},
  journal={arXiv preprint arXiv:2608.11739},
  year={2026}
}

@article{kang2026x,
  title={X-tokenizer: A multimodal action tokenizer for vision-language-action pretraining},
  author={Kang, Miracle and Shi, Lights and Liang, Lucy and Gan, Roy and Liu, Dongxiu and Zhang, Pushi and Chen, Sylas and Qin, Shawn and Zheng, Yinan and Zheng, Jinliang and others},
  journal={arXiv preprint arXiv:2606.14752},
  year={2026}
}

@article{chen2024mirage,
  title={Mirage: Cross-embodiment zero-shot policy transfer with cross-painting},
  author={Chen, Lawrence Yunliang and Hari, Kush and Dharmarajan, Karthik and Xu, Chenfeng and Vuong, Quan and Goldberg, Ken},
  journal={arXiv preprint arXiv:2402.19249},
  year={2024}
}

@article{chen2024rovi,
  title={Rovi-aug: Robot and viewpoint augmentation for cross-embodiment robot learning},
  author={Chen, Lawrence Yunliang and Xu, Chenfeng and Dharmarajan, Karthik and Irshad, Muhammad Zubair and Cheng, Richard and Keutzer, Kurt and Tomizuka, Masayoshi and Vuong, Quan and Goldberg, Ken},
  journal={arXiv preprint arXiv:2409.03403},
  year={2024}
}

@article{yan2026zeta,
  title={ZETA: A Controlled Study of Zero-Shot Cross-Embodiment VLA Transfer for Tabletop Manipulation},
  author={Yan, Mi and Zhang, Wenhao and Zhang, Zhiqi and Peng, Yu and Wang, Tangxinyu and Zhai, Lingfei and Su, Jiayi and Deng, Shengliang and Peng, Lin and Liu, Yaowei and others},
  journal={arXiv preprint arXiv:2609.02546},
  year={2026}
}

@article{zha2026lap,
  title={Lap: Language-action pre-training enables zero-shot cross-embodiment transfer},
  author={Zha, Lihan and Hancock, Asher J and Zhang, Mingtong and Yin, Tenny and Huang, Yixuan and Shah, Dhruv and Ren, Allen Z and Majumdar, Anirudha},
  journal={arXiv preprint arXiv:2602.10556},
  year={2026}
}

@article{heo2026anycamvla,
  title={AnyCamVLA: Zero-Shot Camera Adaptation for Viewpoint Robust Vision-Language-Action Models},
  author={Heo, Hyeongjun and Woo, Seungyeon and Kim, Sang Min and Kim, Junho and Lee, Junho and Lee, Yonghyeon and Kim, Young Min},
  journal={arXiv preprint arXiv:2603.05868},
  year={2026}
}

@inproceedings{ren2025motion,
  title={Motion tracks: A unified representation for human-robot transfer in few-shot imitation learning},
  author={Ren, Juntao and Sundaresan, Priya and Sadigh, Dorsa and Choudhury, Sanjiban and Bohg, Jeannette},
  booktitle={2025 IEEE International Conference on Robotics and Automation (ICRA)},
  pages={8802--8810},
  year={2025},
  organization={IEEE}
}

@article{cai2026aha,
  title={AHA-WAM: Asynchronous Horizon-Adaptive World-Action Modeling with Observation-Guided Context Routing},
  author={Cai, Jisong and Ling, Long and Chu, Shiwei and Liu, Zhongshan and Kang, Jiayue and Liang, Zhixuan and Xu, Wenjie and Mao, Yinan and Zhang, Weinan and Yang, Xiaokang and others},
  journal={arXiv preprint arXiv:2606.09811},
  year={2026}
}

@article{guo2026unified,
  title={Unified 4d world action modeling from video priors with asynchronous denoising},
  author={Guo, Jun and Li, Qiwei and Li, Peiyan and Chen, Zilong and Sun, Nan and Su, Yifei and Wang, Heyun and Zhang, Yuan and Li, Xinghang and Liu, Huaping},
  journal={arXiv preprint arXiv:2604.26694},
  year={2026}
}

@article{zhao2026faster,
  title={Faster-WAM: Efficient Inference-Time Future Conditioning for Robust World Action Models},
  author={Zhao, Weiheng and Jiang, Haoyi and Shi, Xin and Liu, Liu and Huang, Fan and Su, Zhizhong and Sui, Wei and Wang, Xinggang},
  journal={arXiv preprint arXiv:2608.04404},
  year={2026}
}

@article{yan2026flex,
  title={Flex-$\pi_0$: A Multi-Stream World-Action Model with Compute Flexibility},
  author={Yan, Ge and Liu, Jinghao and Fan, Yuzhi and Cai, Lei and Liao, Minwen and Zhang, Jesse and Fox, Dieter},
  journal={arXiv preprint arXiv:2608.10860},
  year={2026}
}

@article{yang20264d,
  title={4D-WAM: Infusing Spatiotemporal Awareness into World Action Models through Trajectory Fields},
  author={Yang, Lishan and Song, Wenxuan and Wang, Xi and Sheng, Pingyue and Fang, Zheng and Zhou, Ziyang and He, Junjie and Yan, Haodong and Chen, Jiayi and Sun, Nan and others},
  journal={arXiv preprint arXiv:2608.08023},
  year={2026}
}

@article{chen2026flowwam,
  title={FlowWAM: Optical Flow as a Unified Action Representation for World Action Models},
  author={Chen, Yixiang and Li, Peiyan and Xu, Yuan and Ma, Qisen and Yang, Jiabing and Wang, Kai and Yang, Jianhua and An, Dong and Guan, He and Liu, Gaoteng and others},
  journal={arXiv preprint arXiv:2607.13017},
  year={2026}
}

@article{li2026efficient,
  title={Efficient-WAM: A 1B-Parameter World-Action Model with Low-Cost Future Imagination},
  author={Li, Jiajun and Guo, Tiecheng and Ye, Yifan and Zhang, Rongyu and Chi, Xiaowei and Sun, Qianpu and Li, Ying and Lou, Yunfan and Huang, Yan and Lu, Zhihe and others},
  journal={arXiv preprint arXiv:2606.10040},
  year={2026}
}

@article{kim2026cosmos,
  title={Cosmos policy: Fine-tuning video models for visuomotor control and planning},
  author={Kim, Moo Jin and Gao, Yihuai and Lin, Tsung-Yi and Lin, Yen-Chen and Ge, Yunhao and Lam, Grace and Liang, Percy and Song, Shuran and Liu, Ming-Yu and Finn, Chelsea and others},
  journal={arXiv preprint arXiv:2601.16163},
  year={2026}
}

@article{ye2026world,
  title={World action models are zero-shot policies},
  author={Ye, Seonghyeon and Ge, Yunhao and Zheng, Kaiyuan and Gao, Shenyuan and Yu, Sihyun and Kurian, George and Indupuru, Suneel and Tan, You Liang and Zhu, Chuning and Xiang, Jiannan and others},
  journal={arXiv preprint arXiv:2602.15922},
  year={2026}
}

@article{zhang2026native,
  title={Native video-action pretraining for generalizable robot control},
  author={Zhang, Qihang and Li, Lin and Zhang, Luyao and Yang, Shuai and Luo, Yiming and Li, Shuaiting and Wang, Ruilin and Wang, Junke and Shao, Jiahao and Xu, Gangwei and others},
  journal={arXiv preprint arXiv:2607.08639},
  year={2026}
}

@inproceedings{bi2026motus,
  title={Motus: A unified latent action world model},
  author={Bi, Hongzhe and Tan, Hengkai and Xie, Shenghao and Wang, Zeyuan and Huang, Shuhe and Liu, Haitian and Zhao, Ruowen and Feng, Yao and Xiang, Chendong and Rong, Yinze and others},
  booktitle={Proceedings of the IEEE/CVF Conference on Computer Vision and Pattern Recognition},
  pages={35101--35113},
  year={2026}
}

@article{zhi2026motif,
  title={Motif: Learning action motifs for few-shot cross-embodiment transfer},
  author={Zhi, Heng and Tan, Wentao and Zhu, Lei and Li, Fengling and Li, Jingjing and Yang, Guoli and Shen, Heng Tao},
  journal={arXiv preprint arXiv:2602.13764},
  year={2026}
}

@article{ze20243d,
  title={3d diffusion policy: Generalizable visuomotor policy learning via simple 3d representations},
  author={Ze, Yanjie and Zhang, Gu and Zhang, Kangning and Hu, Chenyuan and Wang, Muhan and Xu, Huazhe},
  journal={arXiv preprint arXiv:2403.03954},
  year={2024}
}

@article{abouzeid2025geoaware,
  title={Geoaware-vla: Implicit geometry aware vision-language-action model},
  author={Abouzeid, Ali and Mansour, Malak and Sun, Qinbo and Sun, Zezhou and Song, Dezhen},
  journal={arXiv preprint arXiv:2509.14117},
  year={2025}
}

@inproceedings{pang2025learning,
  title={Learning view-invariant world models for visual robotic manipulation},
  author={Pang, Jing-Cheng and Tang, Nan and Li, Kaiyuan and Tang, Yuting and Cai, Xin-Qiang and Zhang, Zhen-Yu and Niu, Gang and Sugiyama, Masashi and Yu, Yang},
  booktitle={International Conference on Learning Representations},
  volume={2025},
  pages={54853--54876},
  year={2025}
}

@article{tian2024view,
  title={View-invariant policy learning via zero-shot novel view synthesis},
  author={Tian, Stephen and Wulfe, Blake and Sargent, Kyle and Liu, Katherine and Zakharov, Sergey and Guizilini, Vitor and Wu, Jiajun},
  journal={arXiv preprint arXiv:2409.03685},
  year={2024}
}

@article{wang2026xrzero,
  title={Xrzero-g0: Pushing the frontier of dexterous robotic manipulation with interfaces, quality and ratios},
  author={Wang, James and Pu, Primo and Fung, Zephyr and Wang, Alex and Wang, Sam and Deng, Bender and Wang, Kevin and Liu, Zivid and Pan, Chris and Yang, Panda and others},
  journal={arXiv preprint arXiv:2604.13001},
  year={2026}
}

@article{liu2026rdt2,
  title={Rdt2: Exploring the scaling limit of umi data towards zero-shot cross-embodiment generalization},
  author={Liu, Songming and Li, Bangguo and Ma, Kai and Wu, Lingxuan and Tan, Hengkai and Ouyang, Xiao and Su, Hang and Zhu, Jun},
  journal={arXiv preprint arXiv:2602.03310},
  year={2026}
}

@article{chi2024universal,
  title={Universal manipulation interface: In-the-wild robot teaching without in-the-wild robots},
  author={Chi, Cheng and Xu, Zhenjia and Pan, Chuer and Cousineau, Eric and Burchfiel, Benjamin and Feng, Siyuan and Tedrake, Russ and Song, Shuran},
  journal={arXiv preprint arXiv:2402.10329},
  year={2024}
}

@article{ye2026starvla,
  title={StarVLA-$alpha$: Reducing Complexity in Vision-Language-Action Systems},
  author={Ye, Jinhui and Gao, Ning and Yang, Senqiao and Zheng, Jinliang and Wang, Zixuan and Chen, Yuxin and Chen, Pengguang and Chen, Yilun and Liu, Shu and Jia, Jiaya},
  journal={arXiv preprint arXiv:2604.11757},
  year={2026}
}

@article{zhang2026hy,
  title={Hy-embodied-0.5-vla: From vision-language-action models to a real-world robot learning stack},
  author={Zhang, He and Xiang, Lingzhu and Lin, Haitao and Huang, Zeyu and Wang, Minghui and Zhong, Dingyan and Dong, Yubo and Wu, Yihao and Rao, Yongming and Zhang, Dongsheng and others},
  journal={arXiv preprint arXiv:2606.14409},
  year={2026}
}

@article{li2026causal,
  title={Causal world modeling for robot control},
  author={Li, Lin and Zhang, Qihang and Luo, Yiming and Yang, Shuai and Wang, Ruilin and Han, Fei and Yu, Mingrui and Gao, Zelin and Xue, Nan and Zhu, Xing and others},
  journal={arXiv preprint arXiv:2601.21998},
  year={2026}
}

@article{wan2025wan,
  title={Wan: Open and advanced large-scale video generative models},
  author={Wan, Team and Wang, Ang and Ai, Baole and Wen, Bin and Mao, Chaojie and Xie, Chen-Wei and Chen, Di and Yu, Feiwu and Zhao, Haiming and Yang, Jianxiao and others},
  journal={arXiv preprint arXiv:2503.20314},
  year={2025}
}

@article{bu2025agibot,
  title={Agibot world colosseo: A large-scale manipulation platform for scalable and intelligent embodied systems},
  author={Bu, Qingwen and Cai, Jisong and Chen, Li and Cui, Xiuqi and Ding, Yan and Feng, Siyuan and Gao, Shenyuan and He, Xindong and Hu, Xuan and Huang, Xu and others},
  journal={arXiv preprint arXiv:2503.06669},
  year={2025}
}

@inproceedings{tian2026interndata,
  title={Interndata-a1: Pioneering high-fidelity synthetic data for pre-training generalist policy},
  author={Tian, Yang and Yang, Yuyin and Xie, Yiman and Cai, Zetao and Shi, Xu and Gao, Ning and Liu, Hangxu and Jiang, Xuekun and Qiu, Zherui and Yuan, Feng and others},
  booktitle={Proceedings of the IEEE/CVF Conference on Computer Vision and Pattern Recognition},
  pages={976--985},
  year={2026}
}

@article{li2025diffueraser,
  title={Diffueraser: A diffusion model for video inpainting},
  author={Li, Xiaowen and Xue, Haolan and Ren, Peiran and Bo, Liefeng},
  journal={arXiv preprint arXiv:2501.10018},
  year={2025}
}

@article{chen2024diffusion,
  title={Diffusion forcing: Next-token prediction meets full-sequence diffusion},
  author={Chen, Boyuan and Mart{\'\i} Mons{\'o}, Diego and Du, Yilun and Simchowitz, Max and Tedrake, Russ and Sitzmann, Vincent},
  journal={Advances in Neural Information Processing Systems},
  volume={37},
  pages={24081--24125},
  year={2024}
}

@article{zhou2026dexterity,
  title={Dexterity-BEV: Aligning 3D World and Actions for Generalizable Robot Policies Learning},
  author={Zhou, Huayi and Gao, Wei and Lu, Dekun and Liu, Ruiji and Zhang, Zhanqi and Zhang, Ziyang and Chen, Jian and Zhou, Wenlve and Xu, Sheng and Li, Shumin and others},
  journal={arXiv preprint arXiv:2606.02274},
  year={2026}
}

@article{ma2026survey,
  title={A survey on vision--language--action models for embodied ai},
  author={Ma, Yueen and Song, Zixing and Zhuang, Yuzheng and Hao, Jianye and King, Irwin},
  journal={IEEE Transactions on Neural Networks and Learning Systems},
  year={2026},
  publisher={IEEE}
}

@article{wang2026world,
  title={World action models: The next frontier in embodied ai},
  author={Wang, Siyin and Shi, Junhao and Fu, Zhaoyang and He, Xinzhe and Liu, Feihong and Yang, Chenchen and Zhou, Yikang and Fei, Zhaoye and Gong, Jingjing and Fu, Jinlan and others},
  journal={arXiv preprint arXiv:2605.12090},
  year={2026}
}

@article{piseno2026cloak,
  title={Cloak: Zero-Shot Cross-Embodiment Manipulation by Masking the End-Effector from the VLA},
  author={Piseno, Michael and Tevet, Guy and Liu, C Karen},
  journal={arXiv preprint arXiv:2606.22836},
  year={2026}
}

@article{chen2025robotwin,
  title={Robotwin 2.0: A scalable data generator and benchmark with strong domain randomization for robust bimanual robotic manipulation},
  author={Chen, Tianxing and Chen, Zanxin and Chen, Baijun and Cai, Zijian and Liu, Yibin and Li, Zixuan and Liang, Qiwei and Lin, Xianliang and Ge, Yiheng and Gu, Zhenyu and others},
  journal={arXiv preprint arXiv:2506.18088},
  year={2025}
}

@article{bu2024closed,
  title={Closed-loop visuomotor control with generative expectation for robotic manipulation},
  author={Bu, Qingwen and Zeng, Jia and Chen, Li and Yang, Yanchao and Zhou, Guyue and Yan, Junchi and Luo, Ping and Cui, Heming and Ma, Yi and Li, Hongyang},
  journal={Advances in Neural Information Processing Systems},
  volume={37},
  pages={139002--139029},
  year={2024}
}

@article{hu2021know,
  title={Know thyself: Transferable visual control policies through robot-awareness},
  author={Hu, Edward S and Huang, Kun and Rybkin, Oleh and Jayaraman, Dinesh},
  journal={arXiv preprint arXiv:2107.09047},
  year={2021}
}

@article{lepert2025shadow,
  title={Shadow: Leveraging segmentation masks for cross-embodiment policy transfer},
  author={Lepert, Marion and Doshi, Ria and Bohg, Jeannette},
  journal={arXiv preprint arXiv:2503.00774},
  year={2025}
}
\bibliographystyle{iclr2027_conference}

\clearpage 

\appendix

\section{Limitations}

\paragraph{Target-side setup cost.}
Our protocol is zero-shot in the sense that no target-robot demonstration is collected and no parameter is updated, but it is not setup-free. Rendering the canonical gripper trace onto the target observation, which is what lets the refiner compare imagination and observation in a common representation, requires the URDF of the target robot together with the intrinsic and extrinsic parameters of the deployment camera. Both are easy to obtain: a URDF is released by the manufacturer of essentially every commercial arm, and the camera parameters follow from a standard calibration. Although neither is difficult to acquire, together they still add to the cost of deploying the model on a new platform. For a robot with a fixed setup, the camera needs to be calibrated only once.

\paragraph{End-effector types and contact modes.}
The embodiment-agnostic target assumes a parallel gripper. For dexterous hands, the trace would have to encode finger keypoints and contact patterns, which we have not tested. The premise that object motion is independent of the executing robot is also weaker for non-prehensile manipulation, where the shape of the end-effector determines the contact.

\paragraph{Range of viewpoint change.}
The refiner compares RGB images, and our experiments cover moderate camera changes: up to $\pm 15\,$cm with pitch compensation in simulation, and a $15\,$cm shift with a $13^\circ$ tilt on the real robot. Under very large changes, such as moving the camera to the opposite side of the workspace, an RGB-based refiner is expected to fail. Refining with 3D information, such as depth or point clouds, would reduce the dependence on the camera pose, at the cost of relying on depth sensing at test time.

\paragraph{Consistency between predicted video and actions.}
To reduce latency, the action tokens attend to the current observation but not to the future-video tokens, so the predicted actions can be inconsistent with the imagined video.

\paragraph{Stale imagination.}
The reference against which execution is corrected is refreshed once per control cycle rather than continuously. Within a cycle the imagination is therefore held fixed while the scene keeps evolving, and under fast scene dynamics it can become stale before the next refresh, so the refiner compares the current observation against a reference that no longer describes the present state. This bounds how quickly the closed loop can react: disturbances that arise and resolve inside a single cycle are not reflected in the feedback signal at all. Extending the loop to update the imagination online, so that the reference tracks the scene continuously, is a natural next step.

\paragraph{Inference cost.}
Every control cycle requires denoising a future video and decoding it through the VAE, which dominates inference latency. Our asynchronous denoising schedule reduces the latency of the first video, but the remaining cost is still substantial, and in our real-robot deployment we split the model across two GPUs to meet the control rate (Appendix~\ref{sec:realworld-details}). The cost can be absorbed by more capable hardware, yet doing so raises the hardware requirement for deployment rather than removing it, which limits applicability on platforms with a constrained onboard compute budget.

\paragraph{Trajectory discontinuity.}
Because the refiner revises the remaining actions during execution, the commanded trajectory can be discontinuous at the moment a correction is applied. Real-robot deployment therefore needs extra treatment: we ramp the predicted residual in with a linearly increasing weight over $3$ steps and constrain the commanded actions, instead of applying the correction directly. These measures are not embodiment-specific and do not prevent transfer to a new robot, but they add deployment complexity and introduce a trade-off between trajectory smoothness and the responsiveness of the correction.

\section{Simulation Experiments}

\subsection{Embodiment and camera configurations}
\label{sec:sim-setting}
\begin{figure}[h]
\centering
\includegraphics[width=\linewidth]{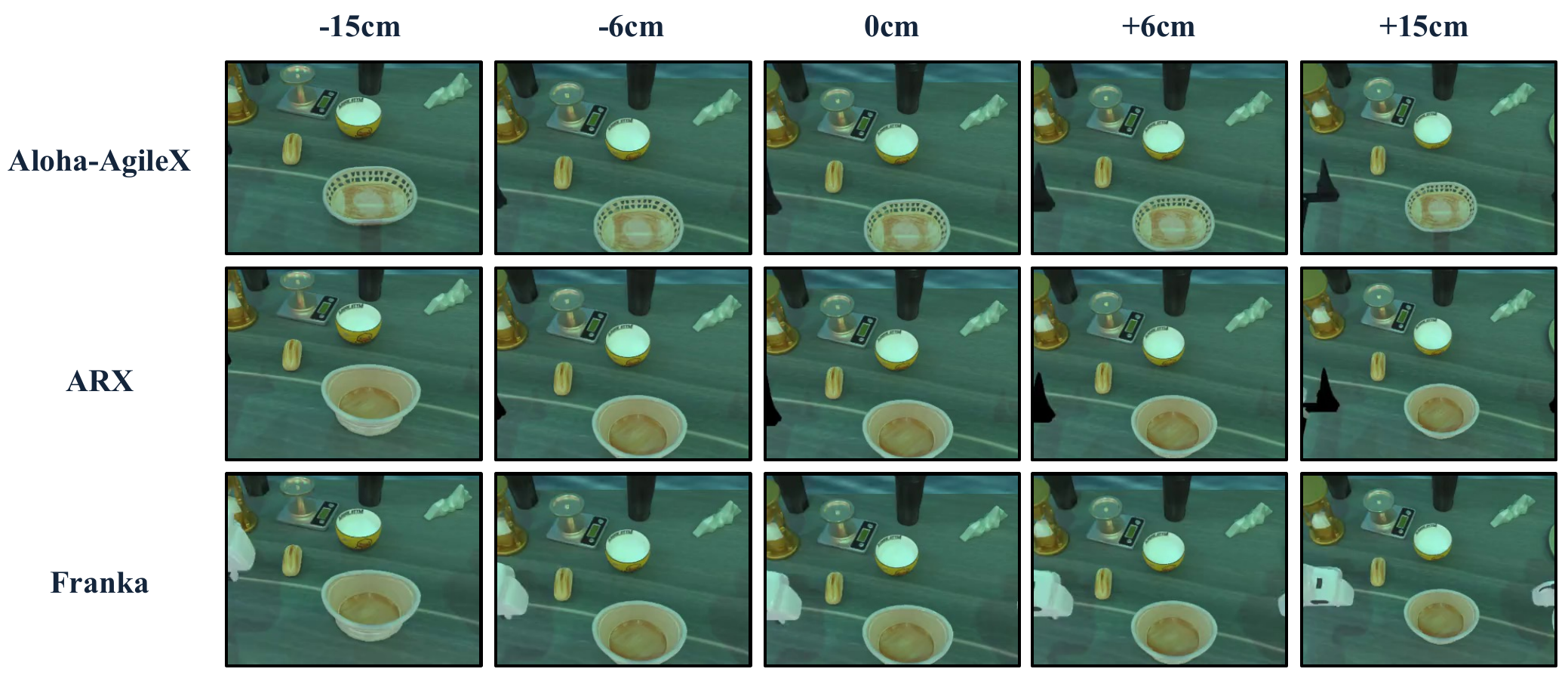}
\caption{Simulation evaluation configurations on RoboTwin~2.0. \textbf{Rows:} the source Aloha-AgileX embodiment and the two unseen embodiments, ARX and Franka. \textbf{Columns:} camera height relative to the training pose, from $-15\,$cm to $+15\,$cm, with the pitch adjusted to keep the workspace in view. Only Aloha-AgileX at $0\,$cm matches the training condition.}
\label{fig:sim-setting}
\end{figure}

Figure~\ref{fig:sim-setting} shows the observations the policy actually receives across the two axes we vary. Each row is one embodiment---the source Aloha-AgileX and the unseen ARX and Franka---and each column is one camera height, from $-15\,$cm to $+15\,$cm relative to the training pose, with the pitch adjusted so that the upper edge of the field of view stays aligned with the top of the workspace. The columns therefore preserve the visible extent of the tabletop while changing how the scene projects onto the image.

Two aspects of the shift are visible in the grid. Along a row, raising or lowering the camera compresses and re-positions the workspace in the image, so the same world location maps to different pixels and the mapping the policy learned during training no longer holds. Down a column, the three embodiments differ in link geometry, thickness, and color, and they occlude different parts of the scene from the same camera pose. The \textbf{default} view used in Tables~\ref{tab:benchmark-random} and~\ref{tab:benchmark-clean} is the $0\,$cm column. The \textbf{raised} and \textbf{lowered} views are not single poses: for each episode the camera height is drawn uniformly from $0$ to $+15\,$cm and from $0$ to $-15\,$cm respectively, so each reported score aggregates over a continuous range of displacements rather than one calibrated offset. The columns in the figure are representative samples from these ranges.

\paragraph{Wrist cameras.} The embodiment-agnostic target is constructed only for the head view, and the wrist-camera images are used in their raw form. We do not edit the wrist views because, in them, the robot appears mainly as its own gripper fingers, and the contact between the fingers and the object is information the policy relies on for grasping and wiping; masking or inpainting the fingers would discard it. Handling different end-effectors in the wrist view, for example by masking them as in Cloak~\citep{piseno2026cloak}, is complementary to our method.

\subsection{Baseline evaluation details and clean-scene results}
\label{sec:baseline-details}
For all baselines we use the official code, and the released weights unless stated otherwise. A fully matched comparison at the pre-training stage is not possible, because the methods are pre-trained on different corpora and none of these corpora is public: LingBot-VA~\citep{li2026causal} uses $16$k hours of robot data and X-WAM~\citep{guo2026unified} uses $5800$ hours, against the $2400$ hours we use (Section~\ref{sec:impl}). We therefore evaluate baseline from its officially released RoboTwin post-trained weights, so that every method is tested in the configuration its authors optimized and report, rather than one we would have to reproduce from an unavailable corpus. Baselines whose action space is defined in joint-pose coordinates cannot be deployed on target robots with a different kinematic structure. For these methods (StarVLA-$\alpha$, Fast-WAM) we retrain a variant with an end-effector-pose action representation, keeping the official training setting unchanged and replacing only the action representation. End-effector pose provides an embodiment-agnostic interface that can be executed on the other arms through their inverse-kinematics solvers. $\pi_{0.5}$ has no official RoboTwin~2.0 checkpoint, so we train it ourselves with its official code. LAP is post-trained from its released checkpoint on the same data, with bimanual actions written as per-arm language clauses. All methods are trained on the same official RoboTwin~2.0 data, $550$ trajectories for each of the $50$ tasks, act in end-effector space, and are executed on each robot through the robot-specific inverse-kinematics solver provided by the simulator.

Table~\ref{tab:benchmark-clean} reports the clean-scene test-time cross-embodiment results on RoboTwin~2.0, complementing the randomized-scene results in the main text; the two settings follow the same trend.

\begin{table}[h]
\centering
\renewcommand{\arraystretch}{1.2}
\setlength{\tabcolsep}{3pt}\small
\caption{Clean-scene test-time cross-embodiment results on the bimanual RoboTwin~2.0 benchmark (success rate, \%). Same protocol as Table~\ref{tab:benchmark-random} but without scene randomization. Best per column in \textbf{bold}.}
\label{tab:benchmark-clean}
\begin{tabular}{l ccc ccc ccc}
\toprule
\multirow{2}{*}{\textbf{Method}} & \multicolumn{3}{c}{\textbf{Aloha-AgileX} (source)} & \multicolumn{3}{c}{\textbf{ARX} (unseen)} & \multicolumn{3}{c}{\textbf{Franka} (unseen)} \\
\cmidrule(lr){2-4}\cmidrule(lr){5-7}\cmidrule(lr){8-10}
& Default & Raised & Lowered & Default & Raised & Lowered & Default & Raised & Lowered \\
\midrule
$\pi_{0.5}$ & 84.1 & 66.0 & 51.2 & 55.9 & 40.1 & 34.3 & 20.6 & 14.1 & 14.2 \\
LAP & 84.4 & 50.8 & 45.2 & 58.2 & 38.6 & 37.8 & 11.6 & 9.7 & 8.0 \\
RotVLA & 89.6 & 32.5 & 24.8 & 46.5 & 16.7 & 12.8 & 13.6 & 12.0 & 7.1 \\
StarVLA-$\alpha$ & 88.2 & 35.3 & 31.9 & 55.5 & 27.9 & 19.7 & 19.2 & 13.4 & 12.4 \\
Hy-VLA & 90.9 & 50.8 & 40.3 & 61.6 & 33.7 & 27.1 & 14.7 & 12.9 & 9.1 \\
\midrule
Fast-WAM & 91.9 & 57.8 & 51.1 & 57.2 & 31.7 & 34.2 & 25.5 & 17.4 & 16.2 \\
LingBot-VA & \bs{92.9} & 53.1 & 41.7 & 70.6 & 46.8 & 38.7 & 4.2 & 3.8 & 3.8 \\
X-WAM & 89.8 & 70.0 & 58.3 & 42.3 & 33.0 & 31.2 & 19.6 & 16.9 & 17.1 \\
\midrule
\rowcolor{gray!12}
\textbf{CrossWAM (ours)} & 92.0 & \bs{81.4} & \bs{68.3} & \bs{73.4} & \bs{62.2} & \bs{53.7} & \bs{32.5} & \bs{26.9} & \bs{28.1} \\
\bottomrule
\end{tabular}%
\end{table}

\subsection{Comparison with cross-embodiment and camera-robustness methods}
\label{sec:bolt-on}
A natural alternative to our design is to keep a standard WAM and attach an existing technique that targets one axis of the shift. We test this on top of Fast-WAM initialized from the same pretrained backbone as CrossWAM (Fast-WAM (Pretrained)): \textbf{Fast-WAM~+~Mirage} adds the cross-embodiment method Mirage~\citep{chen2024mirage}, which repaints the robot to bridge morphology gaps, and \textbf{Fast-WAM~+~Dex-BEV} adds the camera-robustness method Dex-BEV~\citep{zhou2026dexterity}. Table~\ref{tab:bolt-on} reports their results on all three embodiments and camera views, in both clean and randomized scenes.

Mirage acts purely at test time: it detects the robot in the observation and replaces it with a rendering of the training embodiment, so the policy sees an input closer to its training distribution. On the source Aloha-AgileX embodiment there is nothing to replace, and the method reduces exactly to Fast-WAM (Pretrained). On the unseen embodiments, it does narrow the appearance gap, but only partially, because the substituted robot never matches the training embodiment exactly---the replacement is rendered at the target robot's joint configuration and under the deployment camera, so residual differences in link geometry, occlusion, and contact appearance survive the substitution. Being a test-time procedure also makes the result contingent on two upstream steps that the policy does not control: the robot must first be segmented correctly in the observation, and the replacement must be rendered plausibly enough for the policy to treat it as in-distribution. Where either step degrades, so does the correction, and no part of this pipeline addresses the camera shift at all.

Dex-BEV attacks the other axis by projecting the scene into a fixed canonical view, so that a camera at an unfamiliar pose is mapped back to the viewpoint the policy was trained on. The table shows this does recover part of the loss under the raised and lowered cameras. Two properties limit how far it goes. First, projecting a single view into a canonical frame discards information: regions visible from the deployment camera but not representable in the canonical view, and regions the projection leaves unfilled, both produce artifacts that never occur during training, where the projection is applied to the training view and is therefore nearly lossless. Second, the network consumes both the projected view and the raw observation; the projected stream is canonicalized, but the observation stream still moves with the camera, so a viewpoint-dependent input remains in the model.

\begin{table}[t]
\centering
\renewcommand{\arraystretch}{1.2}
\setlength{\tabcolsep}{3pt}\small
\caption{Comparison of different baselines against CrossWAM (success rate, \%) on the source Aloha-AgileX and the unseen ARX and Franka embodiments, under default, raised, and lowered camera views, in clean and randomized scenes. $^{*}$Mirage operates purely at test time by replacing the robot in the observation, so on the source embodiment it is inactive and reduces exactly to Fast-WAM (Pretrained). All baselines in this table use the same pretrained backbone as CrossWAM; Mirage is evaluated without depth-based reprojection. Best per column in \textbf{bold}.}
\label{tab:bolt-on}
\begin{tabular}{l ccc ccc ccc}
\toprule
\multirow{2}{*}{\textbf{Method}} & \multicolumn{3}{c}{\textbf{Aloha-AgileX} (source)} & \multicolumn{3}{c}{\textbf{ARX} (unseen)} & \multicolumn{3}{c}{\textbf{Franka} (unseen)} \\
\cmidrule(lr){2-4}\cmidrule(lr){5-7}\cmidrule(lr){8-10}
& Default & Raised & Lowered & Default & Raised & Lowered & Default & Raised & Lowered \\
\midrule
\multicolumn{10}{l}{\textit{Clean scene}} \\
Fast-WAM (Pretrained) & \bs{92.1} & 68.3 & 59.5 & 64.2 & 43.4 & 44.2 & 27.2 & 20.7 & 18.9 \\
\;\;+ Mirage & \bs{92.1}$^{*}$ & 68.3$^{*}$ & 59.5$^{*}$ & 70.3 & 49.6 & 45.7 & 30.8 & 23.5 & 20.7 \\
\;\;+ Dex-BEV & 91.3 & 71.5 & 65.2 & 63.3 & 49.9 & 47.2 & 27.3 & 22.8 & 23.1 \\
\rowcolor{gray!12}
\textbf{CrossWAM (ours)} & 92.0 & \bs{81.4} & \bs{68.3} & \bs{73.4} & \bs{62.2} & \bs{53.7} & \bs{32.5} & \bs{26.9} & \bs{28.1} \\
\midrule
\multicolumn{10}{l}{\textit{Randomized scene}} \\
Fast-WAM (Pretrained) & \bs{91.7} & 68.8 & 61.6 & 61.9 & 36.4 & 42.0 & 25.9 & 17.0 & 16.2 \\
\;\;+ Mirage & \bs{91.7}$^{*}$ & 68.8$^{*}$ & 61.6$^{*}$ & 65.2 & 40.7 & 47.9 & 27.1 & 19.0 & 19.8 \\
\;\;+ Dex-BEV & 90.9 & 74.2 & 64.9 & 61.1 & 47.2 & 49.7 & 25.7 & 20.8 & 21.5 \\
\rowcolor{gray!12}
\textbf{CrossWAM (ours)} & 91.5 & \bs{81.1} & \bs{72.0} & \bs{71.2} & \bs{60.7} & \bs{56.7} & \bs{33.0} & \bs{26.4} & \bs{28.5} \\
\bottomrule
\end{tabular}
\end{table}

\subsection{How much of the cross-embodiment gap is closed?}
\label{sec:upperbound}
To quantify how far the cross-embodiment results are from an in-domain oracle, Table~\ref{tab:upperbound} reports \textit{default-camera} results on the two unseen embodiments (ARX and Franka) in both clean and randomized scenes. The first row, \textbf{Fast-WAM-ID}, is an \emph{in-domain} reference: for each embodiment it is trained and tested on that embodiment's own data, so it never faces an embodiment shift and upper-bounds what a WAM of this capacity can achieve on the target. All other methods are trained only on the source Aloha-AgileX embodiment and transferred zero-shot; besides the Fast-WAM baseline, we also list the best result achieved by any existing method on each setting (\emph{Best existing method}). The gap between Fast-WAM-ID and these zero-shot methods measures the cost of cross-embodiment transfer, and the gap between Fast-WAM-ID and CrossWAM measures how much of that cost remains after our method. Results show that CrossWAM closes a large fraction of this gap on both embodiments.

\begin{table}[h]
\centering
\renewcommand{\arraystretch}{1.2}
\caption{Default-camera cross-embodiment results on the unseen ARX and Franka embodiments (success rate, \%). Fast-WAM-ID is an in-domain reference trained and tested on each target embodiment's own data (an upper bound); all other methods are trained only on the source Aloha-AgileX embodiment and transferred zero-shot. \emph{Best existing method} is the highest score reached by any prior method on each setting. Best zero-shot result per column in \textbf{bold}.}
\label{tab:upperbound}
\begin{tabular}{lcc cc}
\toprule
\multirow{2}{*}{\textbf{Method}} & \multicolumn{2}{c}{\textbf{ARX}} & \multicolumn{2}{c}{\textbf{Franka}} \\
\cmidrule(lr){2-3}\cmidrule(lr){4-5}
& Clean & Random & Clean & Random \\
\midrule
Fast-WAM-ID (in-domain) & 81.9 & 77.8 & 50.9 & 46.7 \\
\midrule
Fast-WAM & 57.2 & 53.9 & 25.5 & 22.4 \\
Best existing method & 70.6 & 64.5 & 25.5 & 22.4 \\
\textbf{CrossWAM (ours)} & \textbf{73.4} & \textbf{71.2} & \textbf{32.5} & \textbf{33.0} \\
\bottomrule
\end{tabular}
\end{table}

\subsection{Robustness to camera-pose shift}
\begin{figure}[t]
\centering
\includegraphics[width=\linewidth]{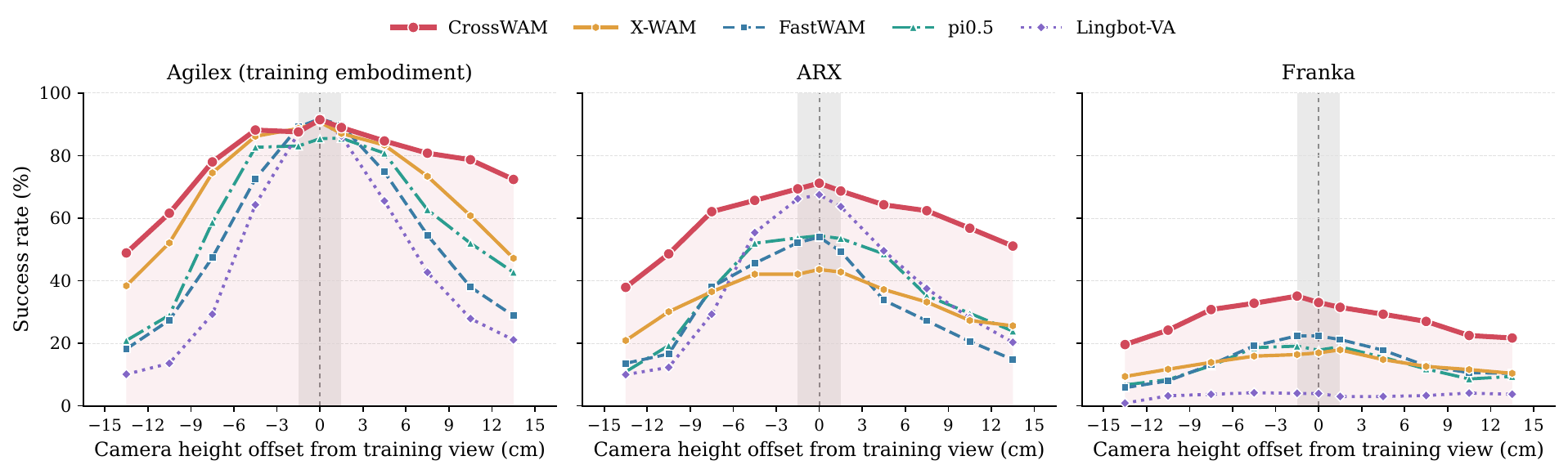}
\caption{Random-scene success rate versus camera-pose shift on RoboTwin~2.0 for the three embodiments (left: Aloha-AgileX; middle: ARX; right: Franka). All methods degrade as the camera moves away from the training pose, but CrossWAM achieves the best accuracy on the unseen ARX and Franka embodiments and exhibits the smallest degradation across the range.}
\label{fig:robustness-curve}
\end{figure}

To characterize how performance changes as the camera moves, Figure~\ref{fig:robustness-curve} plots random-scene success rate against a continuously varying camera pose for each embodiment (Aloha-AgileX, ARX, and Franka). Two observations stand out. First, on the unseen ARX and Franka embodiments CrossWAM attains the highest success across the whole range, consistent with the aggregate results in the main text. Second, and more importantly, while every method degrades as the camera departs from the training pose, CrossWAM degrades the least: its curve is the flattest across all three embodiments. This indicates that the embodiment-agnostic imagination and the imagination--observation refiner make the policy substantially less sensitive to viewpoint change, rather than merely raising performance at a single calibrated pose.

\section{Real-World Experiments}
\label{sec:realworld-details}

\paragraph{Supplementary videos.}
The supplementary material contains rollout videos of CrossWAM on the real robots, covering both tasks (Pick-and-Place and Whiteboard Wiping), both embodiments (the source ARX and the unseen Piper), and both camera heights, so that each deployment condition reported in Table~\ref{tab:real-world} is shown at least once. All videos are played at $2\times$ speed.

\paragraph{Data and tasks.}
We collect $10$ hours of demonstrations for Pick-and-Place and $5$ hours for Whiteboard Wiping, all on the source ARX embodiment under the training camera configuration.

\begin{figure}[h]
\centering
\includegraphics[width=\linewidth]{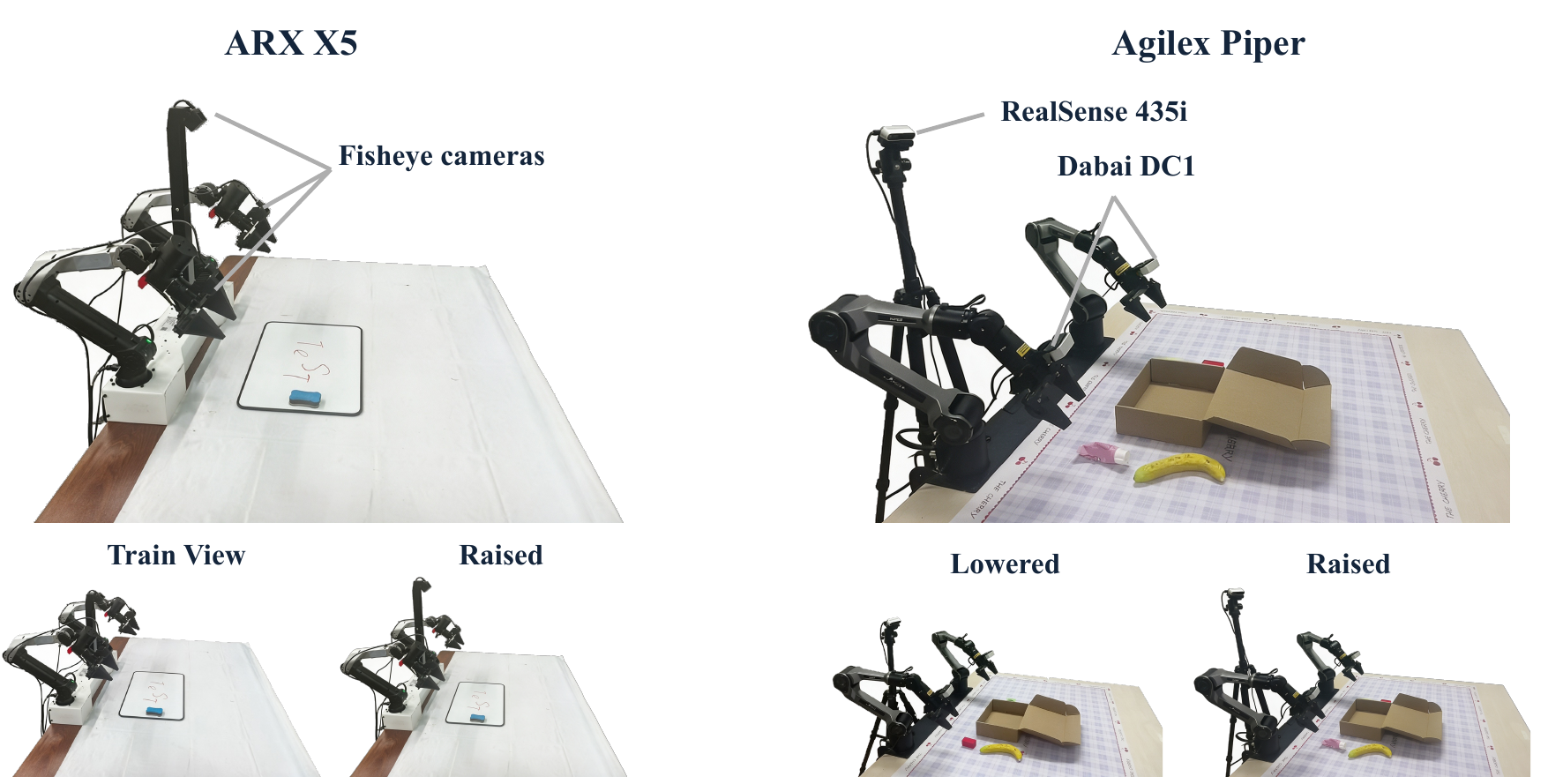}
\caption{Real-world experimental setup. We show the ARX source platform used for data collection and the unseen Piper platform used only at deployment, together with the workspace and the head and wrist camera placements for the two tasks.}
\label{fig:real-setting}
\end{figure}

\paragraph{Robot configuration.}
Figure~\ref{fig:real-setting} shows the hardware setup for both platforms, including the arm layout, the workspace, and the placement of the head and wrist cameras used during data collection and deployment. The source ARX platform is used for data collection and for the ARX evaluation conditions, while the unseen Piper platform, which differs in link geometry and camera mounting, is used only at deployment.

\paragraph{Deployment settings.}
We evaluate four deployment conditions, matching the columns of Table~\ref{tab:real-world}. \textbf{ARX, train view} uses the original data-collection robot and camera. \textbf{ARX, raised} keeps the ARX embodiment but raises the camera by $15\,$cm and rotates it $13^\circ$ downward, so that the visible range of the tabletop is preserved despite the viewpoint change. \textbf{Piper, Lowered} and \textbf{Raised} deploy the unseen Piper embodiment under two camera configurations, where the head camera is placed between the two arms and the two configurations differ by a $15\,$cm spacing. On ARX we use three fisheye cameras, and we undistort the images before feeding them to the model at both training and test time. On Piper, the wrist cameras are Dabai cameras and the head camera is a RealSense~D435i. To accelerate inference, we split the model across two GPUs as shown in Figure~\ref{fig:Asyn denoise}: the video generation and the refiner run on one RTX~4090, while the action expert and the VAE run on a second RTX~4090. The actions produced by the model are executed after $2\times$ temporal interpolation.

\paragraph{Refiner deployment.}
The refiner introduces two practical issues on the real robot: its inference has non-negligible latency, and its correction makes the executed trajectory discontinuous. We address both. First, we run the refiner \emph{asynchronously}: when a correction is due at step $t$, we send the current image to the refiner while actions continue to execute uninterrupted, and once the refiner returns we apply the correction to the subsequent actions. Compared with synchronously waiting for the refiner, this delays the affected actions by only $1$--$2$ steps. Second, to mitigate the discontinuity introduced by the correction, we apply the predicted residual gradually with a linearly increasing weight over $3$ steps rather than all at once. Together these modifications substantially improve the smoothness of the executed trajectory. The refiner is called once per imagined frame, i.e., every $4$ predicted actions, which corresponds to every $8$ executed actions after the $2\times$ temporal interpolation. It shares one RTX~4090 with video generation and takes about $83\,$ms per call, because it processes only the head-camera view and uses $4$ denoising steps; at our control rate of $20\,$Hz, this is less than three control steps. Finally, we skip a refinement step when the predicted offset is abnormally large, which indicates that the imagined future and the executed actions disagree.

\begin{figure}[t]
\centering
\includegraphics[width=\linewidth]{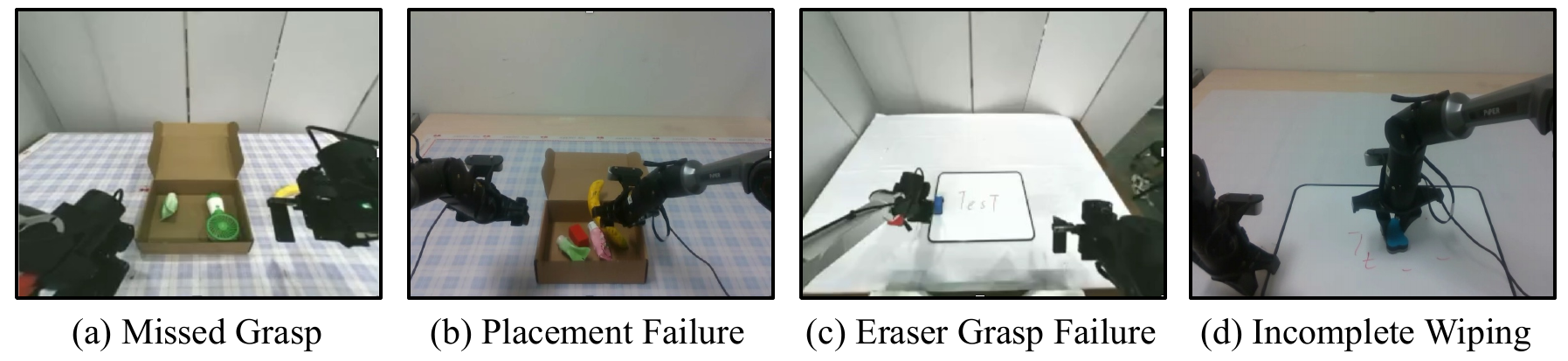}
\caption{Representative real-world failure cases of CrossWAM. \textbf{Pick-and-Place} (a--b): a \emph{missed grasp}, where the gripper closes without securing the object and leaves it on the table, and a \emph{placement failure}, where a grasped object is released outside the container. \textbf{Whiteboard Wiping} (c--d): an \emph{eraser grasp failure}, where the eraser is missed or grasped off-center so that its contact face is misaligned with the board, and \emph{incomplete wiping}, where the arm sweeps the board but the episode ends with part of the surface still marked. All four modes originate from a residual spatial offset at the moment of contact that the refiner reduces but does not fully eliminate.}
\label{fig:failure}
\end{figure}

\begin{figure}[t]
\centering
\includegraphics[width=\linewidth]{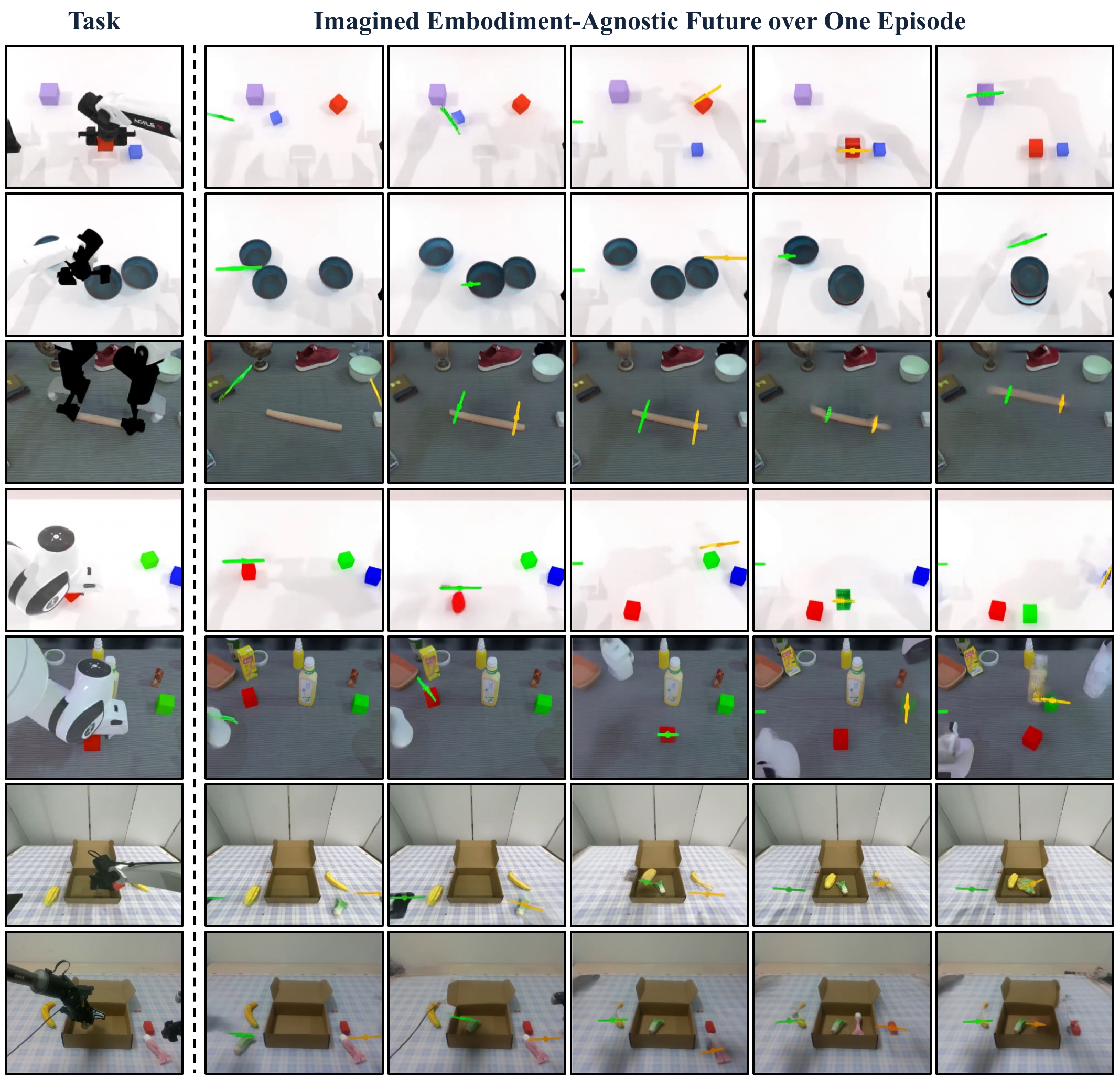}
\caption{Embodiment-agnostic future prediction. The left panel illustrates the task; the remaining panels are frames sampled along a single episode of the imagined future, ordered in time.}
\label{fig:agnostic-target}
\end{figure}

\paragraph{Failure cases.}
We observe distinct failure modes for the two tasks, illustrated in Figure~\ref{fig:failure}. For \emph{Pick-and-Place}, the first mode is a \emph{missed grasp} (Figure~\ref{fig:failure}(a)): the gripper is displaced from the object, so it closes on empty space beside the object or contacts it without securing it, and the object is left on the table. The second mode is a \emph{placement failure} (Figure~\ref{fig:failure}(b)): the object is grasped successfully but is not delivered into the container, being released before the box is reached or at its edge. For \emph{Whiteboard Wiping}, the first mode is an \emph{eraser grasp failure} (Figure~\ref{fig:failure}(c)): the eraser is missed entirely, or it is grasped away from its center; the contact patch is then misaligned and the wiping quality degrades even when the subsequent sweeping motion is executed correctly. The second mode is \emph{incomplete wiping} (Figure~\ref{fig:failure}(d)): the arm keeps sweeping but never covers the whole board, and the episode ends with part of the surface still marked. All four modes share a common origin: a small spatial offset at the moment of contact. This is consistent with the mechanism the method targets, since a new embodiment and a new camera pose both perturb the mapping from pixels to contact positions, and the refiner reduces but does not fully remove the resulting error.

\section{Additional Method Analysis}

\subsection{More ablation study}
\label{sec:short-horizon}
In this section, we show that shortening the action horizon is not a substitute for refinement. A natural objection to our design is that the observation only goes stale because the chunk is long, so simply executing fewer actions before replanning should recover the same benefit without any feedback mechanism. We test this directly. Keeping the model frozen and unchanged, we execute only the first $12$ of the $32$ predicted actions at each step and then replan from the new observation, which doubles the replanning frequency relative to our default setting. Table~\ref{tab:short-horizon} reports the result: performance does not improve but drops, and it drops in every camera configuration.

\begin{table}[t]
\centering
\renewcommand{\arraystretch}{1.2}
\setlength{\tabcolsep}{3pt}\small
\caption{Effect of shortening the executed action horizon at inference (success rate, \%, randomized scene). The model is frozen and identical in all rows; only the number of actions executed before replanning changes. Executing $12$ instead of $24$ actions doubles the replanning frequency yet degrades performance everywhere.}
\label{tab:short-horizon}
\begin{tabular}{l  ccc}
\toprule
\textbf{Variant} & Default & Raised & Lowered \\
\midrule
Fast-WAM (Pretrained, $24$ actions) &  61.9 & 36.4 &42.0  \\
Fast-WAM (Pretrained, $12$ actions)  & 57.5 & 27.9 & 29.8 \\
\rowcolor{gray!12}
CrossWAM ($24$ actions) &  \bs{71.2} & \bs{60.7} & \bs{56.7}  \\
\bottomrule
\end{tabular}
\end{table}

Two mechanisms explain the drop. The first is a consequence of how an action chunk is distributed in time. The actions near the beginning of a chunk are predicted for states close to the conditioning observation, so they carry small displacements, whereas the later actions cover the larger motion that actually advances the task. Truncating the chunk keeps only the small-displacement prefix and discards the rest, so each replanning cycle advances the end-effector by a short distance. The executed trajectory becomes slow, and where a phase of the task requires deliberate low-speed motion the commanded displacement can fall below what is needed to make progress at all, leaving the arm effectively stationary until the episode times out.

The second is that replanning more often does give the policy a fresher observation, but it does not change what the policy infers from that observation. Under an embodiment or viewpoint shift the mapping from pixels to spatial positions is systematically biased, so every replanning step re-applies the same biased mapping to a new image and introduces a fresh offset of its own. Error therefore still accumulates, a shorter horizon slows this accumulation down, but it does not stop it, and nothing in an action chunk ever measures how far execution has drifted from what was intended. That is what the imagination--observation refiner supplies: by comparing the imagined future against the realized observation it estimates the accumulated discrepancy and subtracts it, which is a different function from predicting more often and cannot be obtained by any choice of horizon.

\paragraph{Refinement interval.}
We also vary how often the refiner is called (Table~\ref{tab:refine-interval}, Aloha-AgileX, randomized scenes). An interval of $4$ actions, i.e., one call per imagined frame, is the smallest possible, since the imagined video has one frame per $4$ actions. More frequent refinement is better: calling the refiner every $4$ actions instead of every $12$ raises success by $4.1$ and $4.5$ points under the raised and lowered cameras, because drift is corrected before it accumulates. Most of the gain is already reached at an interval of $8$; going from $8$ to $4$ adds a further $0.9$ and $0.6$ points.

\begin{table}[h]
\centering
\renewcommand{\arraystretch}{1.2}
\setlength{\tabcolsep}{6pt}\small
\caption{Effect of the refinement interval (success rate, \%, Aloha-AgileX, randomized scenes).}
\label{tab:refine-interval}
\begin{tabular}{lcc}
\toprule
Refinement interval & Raised & Lowered \\
\midrule
Every $12$ actions & 77.0 & 67.5 \\
Every $8$ actions & 80.2 & 71.4 \\
Every $4$ actions (default) & \bs{81.1} & \bs{72.0} \\
\bottomrule
\end{tabular}
\end{table}

\subsection{Visualizing the embodiment-agnostic future}
\label{sec:agnostic-vis}
To verify that the imagined future is genuinely embodiment-agnostic, we visualize the future images the model generates at inference along a single episode (Figure~\ref{fig:agnostic-target}). Throughout the rollout the imagined frames contain no robot body: the arm is absent and its motion is expressed only through the canonical gripper trace, so the predicted future encodes object motion, contact, and task progress rather than the identity of the executing robot. Because nothing in these frames reveals which arm produced them, the same imagined future can be shared across embodiments. This confirms that the target defined in Section~\ref{sec:method} makes the imagined future depend on the task rather than the embodiment, which is the property that enables the cross-embodiment transfer reported in the main results.

\subsection{Magnitude of the refiner's correction under viewpoint shift}
\label{sec:refiner-stats}
\begin{figure}[t]
\centering
\includegraphics[width=\linewidth]{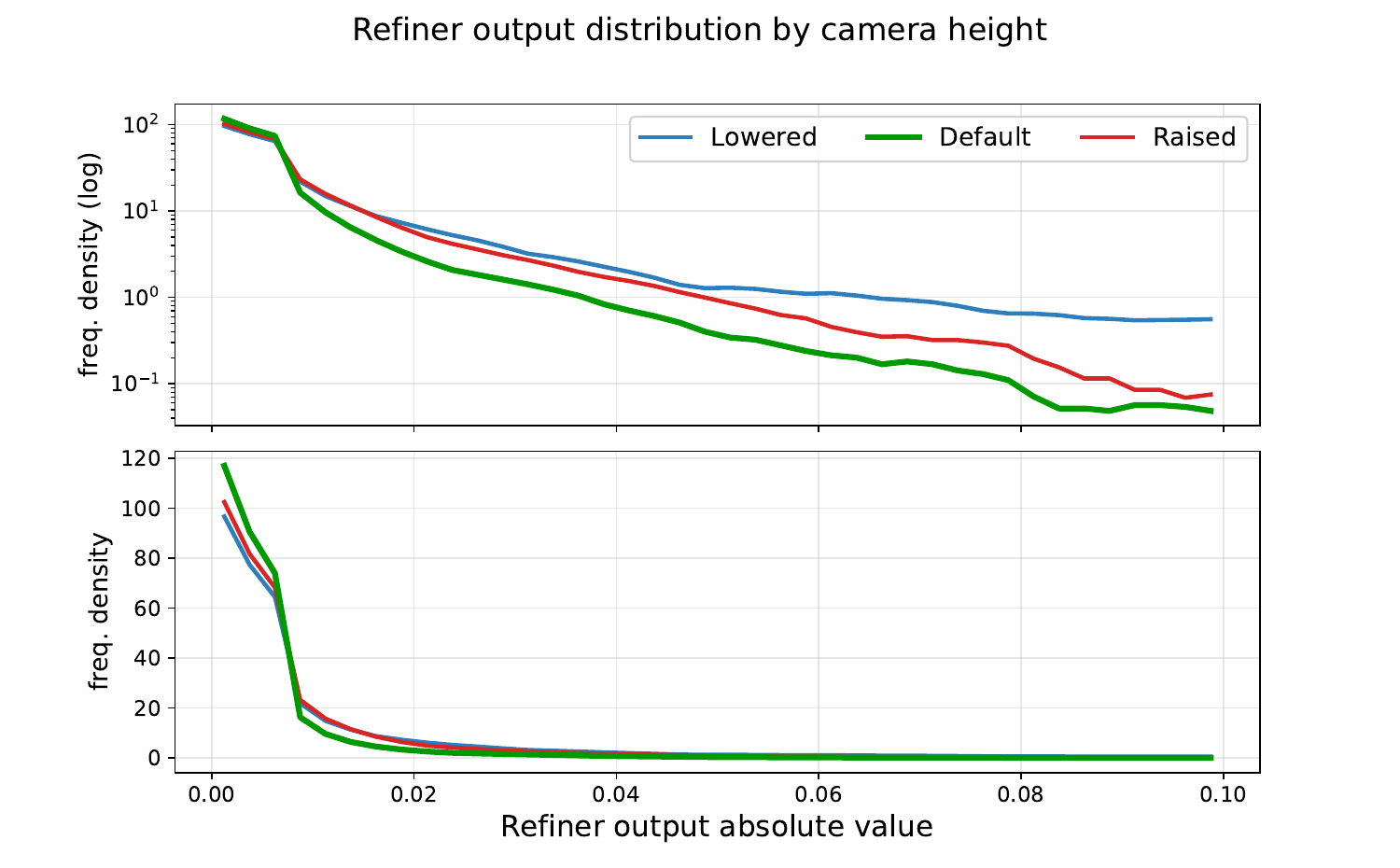}
\caption{Frequency of the refiner's absolute output magnitude $|\delta|$ on the simulation test set under the default, raised, and lowered camera poses, shown with a linear (top) and a logarithmic (bottom) vertical axis. Default-view corrections concentrate near zero, whereas the raised and lowered views produce substantially more mass at larger magnitudes (roughly $|\delta| \geq 0.01$), showing that the refiner scales its correction with the severity of the viewpoint shift.}
\label{fig:refiner-stats}
\end{figure}

To examine how the refiner responds to a viewpoint change, we collect its outputs over the simulation test set and plot the frequency of the absolute translation correction magnitude $|\delta|$ under the default, raised, and lowered camera poses (Figure~\ref{fig:refiner-stats}); we show the same histogram with a linear and a logarithmic vertical axis, as the log axis makes the tails easier to read. Under the default camera the corrections concentrate near zero, indicating that when the viewpoint matches training the imagined future and the observation already agree and little correction is needed. Under the raised and lowered cameras, the distribution shifts to larger magnitudes: beyond $|\delta| \approx 0.01$m the frequency is markedly higher than under the default view. This shows that the refiner does not emit a fixed offset but scales its correction with the severity of the viewpoint-induced discrepancy, applying larger residuals precisely when the camera shift biases the open-loop actions the most.

\begin{table}[t]
\centering
\renewcommand{\arraystretch}{1.2}
\setlength{\tabcolsep}{3.4pt}
\caption{Future-prediction quality and latency under asynchronous denoising on unseen RoboTwin~2.0 episodes. Metrics are reported for the near future frames (Near) and far future frames (Far). \emph{Training} is the noise schedule the model was trained with and \emph{Inference} the schedule used to decode; the third row is the mismatched case, where the fast schedule is applied to a synchronously trained model. Best per column in \textbf{bold}.}
\label{tab:async-quality}
\begin{tabular}{ll cc cc cc c}
\toprule
\multirow{2}{*}{\textbf{Training}} & \multirow{2}{*}{\textbf{Inference}}  & \multicolumn{2}{c}{PSNR\,$\uparrow$} & \multicolumn{2}{c}{SSIM\,$\uparrow$} & \multicolumn{2}{c}{LPIPS\,$\downarrow$} & \multirow{2}{*}{Latency\,$\downarrow$} \\
\cmidrule(lr){3-4}\cmidrule(lr){5-6}\cmidrule(lr){7-8}
& & Near & Far & Near & Far & Near & Far & \\
\midrule
Synchronous & sync & 29.93 & 28.14 & 0.924 &  0.912& 0.062 & 0.078 & 559ms \\
Synchronous & async  & 29.93 & 26.66 & 0.923 & 0.899 & 0.062 & 0.087 & \bs{288ms} \\
\rowcolor{gray!12}
\textbf{Asynchronous (ours)} & async & \bs{29.98} & \bs{28.20} & \bs{0.925} & \bs{0.914} & \bs{0.061} & \bs{0.076} & \bs{288ms} \\
\bottomrule
\end{tabular}
\end{table}

\subsection{Asynchronous denoising requires matched training}
We evaluate future-prediction quality on held-out RoboTwin~2.0 episodes that are unseen during training, reporting PSNR, SSIM, and LPIPS separately for the near future frames (Near) and the far future frames (Far), together with the latency of the first video prediction (Table~\ref{tab:async-quality}). We compare four configurations: the synchronously trained baseline decoded synchronously steps; the same baseline forced to decode asynchronously at test time; and our model trained with the asynchronous schedule and decoded asynchronously. Applying the fast schedule to the synchronously trained baseline degrades the far frames sharply (Far PSNR drops from $28.14$ to $26.66$ and LPIPS rises from $0.078$ to $0.087$), because the model never saw the near latent run ahead of the far latent during training and cannot denoise the far frames from an out-of-distribution noise configuration. Our model, trained with ordered noise levels (Eq.~\ref{eq:async-train}), suffers no such degradation: it matches the synchronous baseline on the near frames and is in fact slightly better on the far frames ($28.20$ vs.\ $28.14$ PSNR, $0.076$ vs.\ $0.078$ LPIPS), while the fast schedule reduces latency to 288ms. Asynchronous denoising is therefore not a free inference-time trick but a capability that emerges only when training exposes the model to the asymmetric noise levels it will face at test time.

\end{document}